\documentclass[10pt,twocolumn,letterpaper]{article}

\usepackage[pagenumbers]{cvpr} 

\usepackage{listings}
\usepackage{tcolorbox}

\definecolor{cvprblue}{rgb}{0.21,0.49,0.74}
\usepackage[pagebackref,breaklinks,colorlinks,allcolors=cvprblue]{hyperref}

\usepackage{xcolor}
\usepackage{colortbl}
\usepackage{tabularx}
\usepackage{multirow}
\providecommand{\benchmarkgain}[1]{\,{\scriptsize\textcolor[rgb]{1,0.4,0}{(#1)}}}
\newcommand{\lrp}[1]{\textcolor{red}{#1}}

\def\confName{CVPR}
\def\confYear{2027}

\title{CoEgoGuide: Learning Handler-Aware Navigation for Robot Guide Dogs 
\\from Paired Robot and Human Egocentric Views}

\author{
Ruiping Liu$^{1}$%
\thanks{Equal contribution.}%
\kern0.5em%
\thanks{Corresponding author: Ruiping Liu
(\texttt{ruiping.liu@kit.edu}).},
Wenjun Zhan$^{1}$\footnotemark[1],
Moyang Li$^{2}$,
Peter Seungjune Lee$^{1}$,\\
Silas Gramlich$^{1}$,
Qian Yin$^{1}$,
Shaofang Quan$^{1}$,
Shiyao Li$^{3}$,
Junwei Zheng$^{1}$,\\
Jieneng Chen$^{4}$,
Kunyu Peng$^{1}$,
Katja Mombaur$^{1}$,
Daniel Barath$^{2}$,
Rainer Stiefelhagen$^{1}$\\[0.5em]
{\small
$^{1}$Karlsruhe Institute of Technology \quad
$^{2}$ETH Zurich
}\\
{\small
$^{3}$\'Ecole Nationale des Ponts et Chauss\'ees \quad
$^{4}$Stanford University
}\\[0.4em]
{\small\url{https://ruipingl.github.io/CoEgoGuide/}}
}

\begin{document}
\twocolumn[{
\renewcommand\twocolumn[1][]{#1}
\maketitle
\begin{center}

\vspace{-1cm}
\vspace{2mm}

\includegraphics[width=\linewidth]{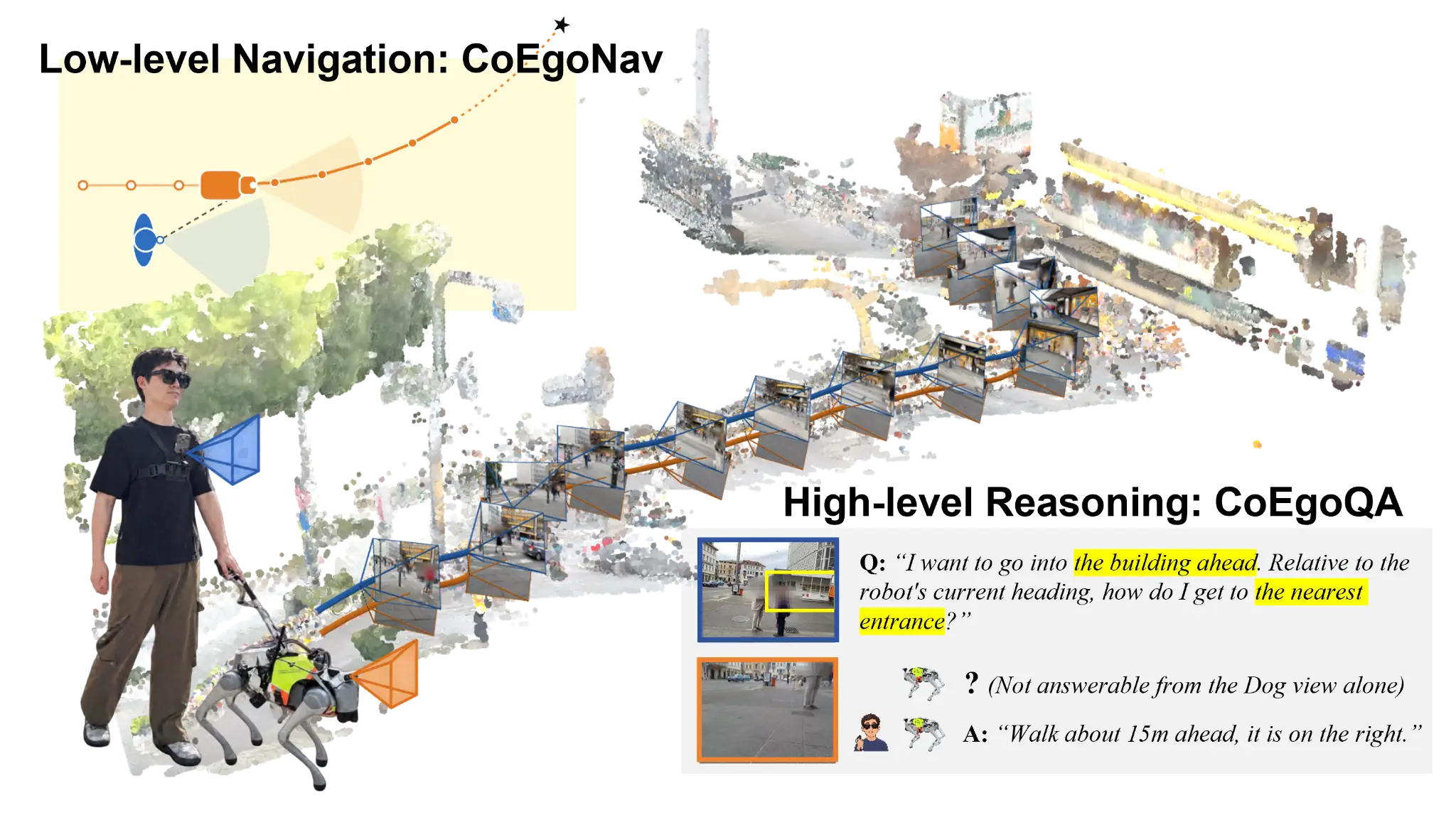}
\captionsetup{skip=0pt}
\captionof{figure}{\textbf{Overview of CoEgoGuide}, the first dataset focused on handler safety in robotic guide-dog navigation.
Participants use our recording platform (bottom left) to collect paired observations in diverse environments, such as the crowded street shown here, capturing the visual asymmetry between the \textcolor{blue}{Human} and the \textcolor{orange}{Dog}.
We construct CoEgoNav and CoEgoQA benchmarks to support low-level navigation and high-level reasoning evaluation, respectively.}
\label{fig:teaser}
\end{center}
}]

\begingroup
\renewcommand{\thefootnote}{\fnsymbol{footnote}}

\footnotetext[1]{Equal contribution.}

\footnotetext[2]{Corresponding author: Ruiping Liu
(\texttt{ruiping.liu@kit.edu}).}

\endgroup

\begin{abstract}

Robotic guide dogs should safeguard their handlers through shared environmental awareness, yet existing navigation and reasoning methods rely solely on robot observations and neglect the handler. To bridge this gap, we consider compensating for the robot’s limited perspective by using a chest-mounted smartphone, a sensor-rich device that most people already own, to capture the handler’s egocentric view. We introduce CoEgoGuide, to our knowledge the first real-world dataset dedicated to supporting handler safety in robotic guide dog navigation. To collect this data, we built a recording system that pairs a quadruped robot with the chest-mounted smartphone. Sighted participants emulate a blind handler’s walking configuration and steer the robot with a handle-mounted joystick. The dataset comprises 178 trajectories covering 9.79 hours and 20.7 km across three European cities, with synchronized multimodal recordings and camera trajectories aligned in a shared metric frame. We establish two complementary offline benchmarks, CoEgoNav for low-level point navigation and CoEgoQA for high-level reasoning with 2,041 multiple-choice questions across ten tasks spanning past, present, and future. Extensive experiments with two point-navigation models and seven proprietary and open-weight MLLMs show that adding the human view reduces average displacement error by up to 12.9\% relative to robot-only post-training and improves mean QA accuracy by 7.3 to 13.6 percentage points across all MLLMs. Evaluation on an external urban navigation dataset further demonstrates cross-dataset transfer. Data and code will be released upon acceptance.
\end{abstract}    
\section{Introduction}
\label{sec:intro}

An estimated 43.3 million people worldwide are blind, and a further 295 million live with moderate to severe vision impairment~\cite{bourne2021trends}. For people who are blind or have low vision (BLV), a guide dog is one of the most effective mobility aids. The dog actively leads its handler along a straight line of travel and around obstacles and hazards~\cite{hwang2024towards}, which improves travel performance~\cite{lloyd2008guide1} and brings independence and confidence~\cite{whitmarsh2005benefits}.
However, training a single guide dog costs more than \$40,000~\cite{wirth2008economic}, and only about 5\% of people who are blind or have low vision work with one~\cite{murillo2016cane}. This gap has motivated robotic guide dogs built on quadruped platforms, which can be mass produced at low cost~\cite{xiao2021robotic,hwang2023system,cai2024navigating}. 

Successfully guiding a person with a guide dog relies on an awareness of the environment shared by the two embodiments moving through it~\cite{hwang2024towards,liu2026coego}. Yet the two embodiments inherently face a view asymmetry problem~\cite{liu2026coego}. Bent branches and bank barriers, for instance, are obstacles for the human but often remain unobserved by the dog~\cite{hwang2024towards}. Shared environmental awareness becomes even more critical in crowded places~\cite{kayukawa2019bbeep, lloyd2008guide2, kayukawa2020guiding}. However, research on robotic guide dogs~\cite{xiao2021robotic, chen2023quadruped, defazio2023seeing, 
hwang2025guidenav, 
chu2026abotn0}, so far, has focused on how the quadruped itself navigates, with little regard for human safety. 
To bring human safety into robotic guide dog navigation, we investigate \textit{how to model the mobility of both embodiments together with their respective observations} and evaluate \textit{how incorporating the human view as an auxiliary input contributes to low-level navigation and high-level reasoning}.

We therefore introduce \textbf{CoEgoGuide, the first real-world dataset that pairs the egocentric views} of a robotic guide dog and its accompanying human walker. It comprises $178$ trajectories spanning $9.79$ hours and $20.7$ km across three European cities, with synchronized multimodal recordings of \textit{streets}, \textit{campuses}, and \textit{parks} under varied weather and lighting conditions (\textit{sunny}, \textit{cloudy}, and \textit{night}). To emulate walking with a guide dog, we build a recording system that connects a quadruped robot to the walker through a guide dog harness and handle. A chest-mounted smartphone, a sensor-rich device users may already own, captures a stable body-aligned human perspective, while a joystick on the handle lets the walker steer the robot based on their own egocentric observations. We combine LiDAR-inertial odometry with visual reconstruction to recover both camera trajectories in a shared metric frame and enrich the recordings with semantic and event annotations. Building on these recordings, we establish \textbf{two complementary offline benchmarks for low-level navigation and high-level reasoning}. \textbf{CoEgoNav} formulates point navigation for robotic guide dogs following the setting of CityWalker~\cite{liu2025citywalker} with the auxiliary view from human. \textbf{CoEgoQA} evaluates Multimodal Large Language Models (MLLMs) with $2{,}041$ multiple-choice questions (MCQ) across ten tasks that probe memory of the past, spatial understanding of the present scene, and reasoning about the future.

We conduct \textbf{extensive experiments} to address three research questions, namely how well existing point-navigation models and MLLMs perform on CoEgoNav and CoEgoQA, whether paired human and robot observations improve navigation and reasoning, and whether models trained on our data generalize beyond the robotic guide dog setting. We evaluate two point-navigation models~\cite{sridhar2024nomad, liu2025citywalker} and seven open-weight~\cite{yang2025qwen3, wang2025internvl3, team2026qwen3, clark2026molmo2, yu2025minicpmv45cookingefficient, team2026gemma} and proprietary~\cite{google2026gemini31flashlite} MLLMs. On CoEgoNav, incorporating the human view reduces NoMaD's average displacement error by 12.9\% relative to robot-only post-training. On CoEgoQA, paired views improve mean accuracy by 7.3 to 13.6 percentage points across seven MLLMs, with the best model reaching 61.6\%. On the external CityWalker test set, NoMaD post-trained on CoEgoNav achieves an average displacement error of 0.76\,m, compared with 0.82\,m when post-trained on CityWalker data. These findings show that the walker's perspective benefits both navigation and reasoning, and that our data support transfer to general urban navigation. The remaining errors reveal that current MLLMs are still limited in understanding paired human and robot views, which motivates the development of models that better integrate and reason over complementary perspectives.

\section{Related Work}
\label{sec:relatedwork}

\subsection{Assistive Navigation and Robotic Guide Dogs}
Studies of guide dog use report benefits for mobility and independence~\cite{lloyd2008guide1,lloyd2008guide2,whitmarsh2005benefits}, and user-centered research identifies the interaction requirements that robotic guides should meet~\cite{hwang2024towards}.
Existing assistive systems address pedestrian avoidance~\cite{kayukawa2019bbeep,kayukawa2020guiding}, physical guidance and comfort~\cite{xiao2021robotic,chen2023quadruped,defazio2023seeing}, and autonomous navigation~\cite{hwang2023system,cai2024navigating,hwang2025guidenav}.
Milo~\cite{golemo2026milo} advances this direction with autonomy for indoor and outdoor guidance, combining mapping, pedestrian detection, and learned obstacle avoidance.
Wheeled guidance systems such as Glide~\cite{ranganeni2023exploring} investigate how user-directed and device-directed control modes support navigation for blind travelers.
Recent work also adds verbal communication and personalized object search~\cite{hayamizu2026woofs,liu2026robofind}, and GuideFetch~\cite{yin2026guidefetch} coordinates heterogeneous guider and fetcher robots for concurrent navigation and object retrieval.
Together, these efforts highlight the need to account for the handler's safety and information needs in robotic guidance.
Co-Ego~\cite{liu2026coego} addresses viewpoint asymmetry by combining robot-level and human-height perception.
CoEgoGuide complements these assistive systems with synchronized human and robot egocentric recordings and two offline benchmarks for studying navigation and reasoning from both perspectives.

\subsection{Generalizable Navigation and Real-World Data}
Generalizable visual navigation has progressed from reusable goal-conditioned policies~\cite{shah2023gnm,shah2023vint,sridhar2024nomad} to foundation models covering multiple tasks and embodiments~\cite{zhang2026navfom,chu2026abotn0,gong2026abot}.
Learning from human walking data and web videos broadens navigation supervision~\cite{liu2025citywalker,wang2026egonav,xia2026wildnav}.
Complementary approaches use predictive world models to evaluate future trajectories~\cite{bar2025navigation} and semantic traversability reasoning to account for embodiment-specific capabilities~\cite{potnis2026catnav}.
Real-world datasets provide social-navigation and multimodal perception records~\cite{karnan2022scand,nguyen2023musohu,waghmare2025sanpo,tuna2026grandtour,liang2025gnd}. Benchmarks and simulation testbeds extend evaluation to urban exploration, navigation, and spatial decision-making~\cite{ju2026urbanground,watanabe2026360cityarena,dalal2026citynav,wang2026cityseeker,liu2026wanderland,han2026wildcity}, alongside work on indoor--outdoor transitions~\cite{zhao2026bridgenav}, social and language-guided navigation~\cite{chen2026socialnav,zhang2026walkwithme,zhang2025mmcnav}, and person tracking~\cite{ye2025tpt,liu2026trackvlapp}.
CoEgoGuide focuses on a traveler and a guide quadruped moving together, aligning their synchronized observations in a shared metric frame.
Their different camera heights, visibility, and relative motion provide a distinct setting for studying coordinated travel.
CoEgoNav uses these recordings to evaluate the contribution of the Human view to trajectory prediction under consistent navigation targets and evaluation protocols.

\subsection{Spatial and Temporal Reasoning for Navigation}
Spatial reasoning benchmarks examine how MLLMs recover geometry, remember environments, understand routes, and associate observations across viewpoints~\cite{yang2025thinkingspace,lin2025mmsivideo,mahendran2026kilometervision,peng2026seeingtogether}.
Related studies connect visual understanding to embodiment-aware navigation traces and hierarchical planning~\cite{windecker2026navitrace,patel2026waytrace}, extend perception to outdoor and low-light environments~\cite{sun2025cityvlm,zhang2026egonight}, and use scene graphs for semantic retrieval and relational reasoning~\cite{fang2026inheritsg,wang2026sgr3}.
Accessibility-oriented datasets further investigate visual guidance and question answering for blind and low-vision users~\cite{ying2026mmwalk,kim2025guidedog}.
CoEgoQA evaluates navigation reasoning on CoEgoGuide's paired human and robot egocentric recordings, covering present scene understanding, past scene and action memory, and future route and action reasoning.
Together with CoEgoNav, it supports complementary offline evaluation of high-level reasoning and low-level trajectory prediction within a shared dataset.
\begin{figure}
    \centering
    \includegraphics[width=\linewidth]{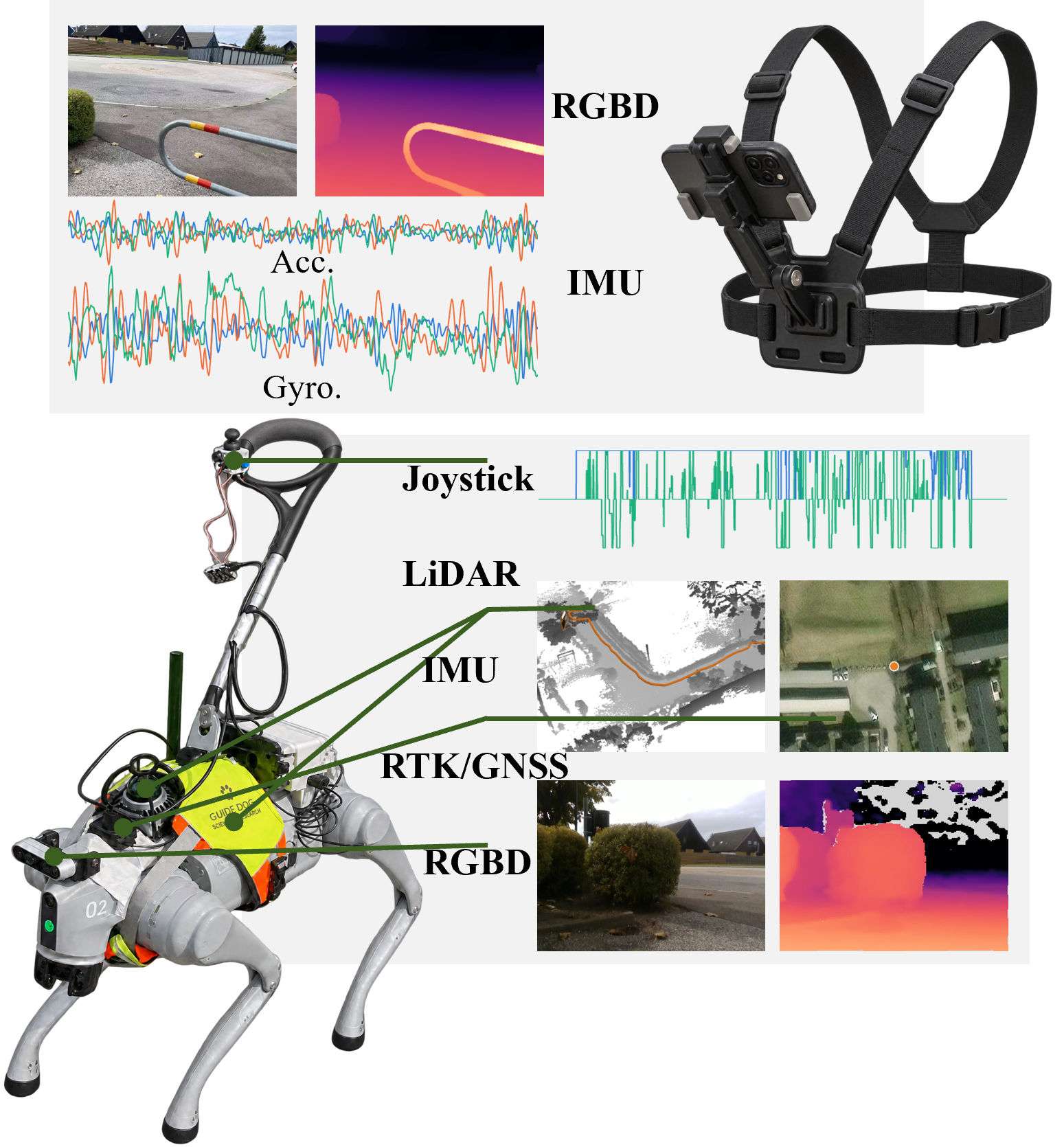}
\caption{\textbf{Recording system.} The system comprises a chest-mounted smartphone and a quadruped robot controlled via a handle-mounted joystick. The smartphone records RGB-D, IMU, and GPS data, while the robot records RGB-D, LiDAR, IMU, and RTK/GNSS data. Joystick control signals are also recorded.}
    \label{fig:hardware}
\vspace{-2mm}

\end{figure}
\section{CoEgoGuide Dataset and Benchmarks}
To model the mobility of the human--robot pair together with their respective observations, we built a recording system to emulate a blind traveler walking with a robotic guide dog (Sec.~\ref{sec:hardware}) and collect large-scale data (Sec.~\ref{sec:collection}), with both camera trajectories aligned in a shared metric frame (Sec.~\ref{sec:pose}).
To evaluate the contribution of both views, we define two complementary offline benchmarks: CoEgoNav (Sec.~\ref{sec:coegonav}) for low-level navigation and CoEgoQA (Sec.~\ref{sec:coegoqa}) for high-level reasoning.
CoEgoNav includes training and test splits for adapting navigation models and evaluating cross-city generalization, while CoEgoQA is reserved for zero-shot evaluation of pretrained MLLMs.
\begin{figure*}
    \centering
    \includegraphics[width=\linewidth]{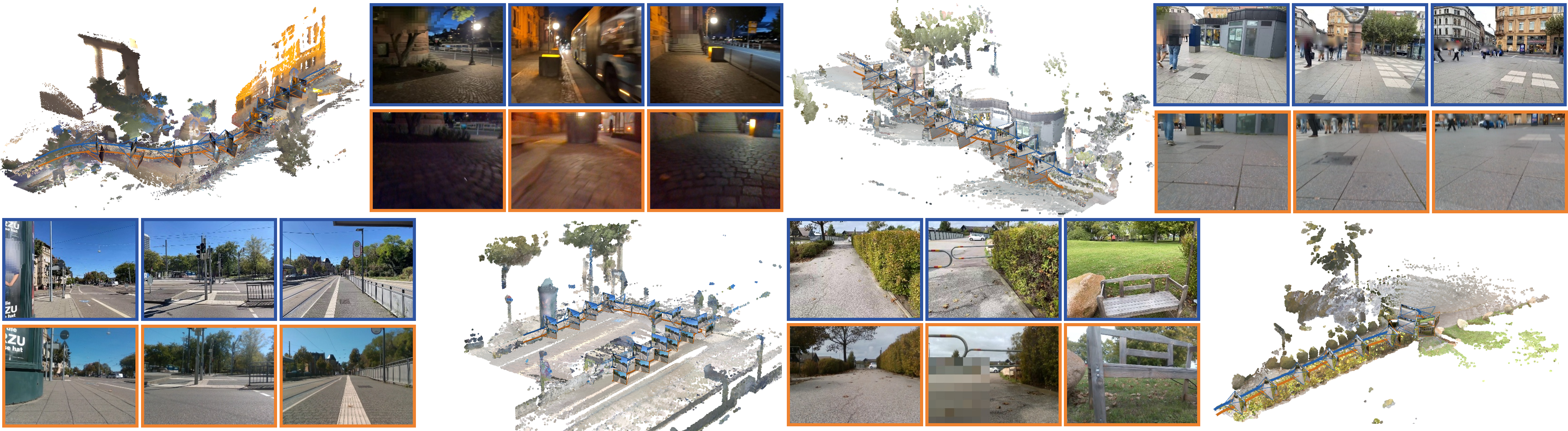}
    \caption{\textbf{Representative scenarios from paired \textcolor{blue}{Human} and \textcolor{orange}{Dog} views.} Old town at night (top left), crowded square (top right), crossing the street from the sidewalk to a bus stop (bottom left), and finding an available bench in a park on a cloudy day (bottom right).}
    \label{fig:scenarios}
\end{figure*}
\subsection{Recording System}
\label{sec:hardware}
\noindent\textbf{Devices.}
A Ruffwear UniFly guide-dog harness and handle connect the walker to a Unitree Go2 quadruped robot (Fig.~\ref{fig:hardware}). A forward-facing Intel RealSense D435i records aligned RGB-D images at $640 \times 480$ pixels for the \emph{Dog view}. The robot also carries a Livox Mid-360 LiDAR with an IMU and a u-blox ZED-F9P GNSS receiver. A chest-mounted iPhone 12 Pro captures the \emph{Human view}, recording RGB video at $1920 \times 1440$ pixels and depth at $320 \times 240$ pixels, alongside IMU and GPS data. We choose a smartphone because users may already own one~\cite{wobbrock2011ability}, while chest mounting provides a body-aligned viewpoint~\cite{pfeil2019analysis}. The two views move independently, and no rigid transform between them is assumed.

\noindent\textbf{Control.} To allow the walker to control the robot based on current observations, we mount an ESP32-based joystick on the guide handle. An onboard bridge converts joystick inputs received over USB serial into velocity commands at $20\,\mathrm{Hz}$. Control commands are logged alongside sensor data.

\noindent\textbf{Synchronization.} Robot streams are recorded locally as ROS~2 bags, while the iPhone transmits sensor streams wirelessly and retains its original full-resolution video. The robot clock is synchronized over the network using \texttt{chrony}. A $1\,\mathrm{Hz}$ robot-to-phone heartbeat enables post-recording estimation of the phone-to-robot clock offset for temporal alignment across views. Both recordings share a session identifier. Among frame pairs with verified clock offsets, the median capture-time difference is 34\,ms, with a 95th percentile of 101\,ms.

\subsection{Data Collection}
\label{sec:collection}

\begin{figure*}
    \centering
    \includegraphics[width=\linewidth]{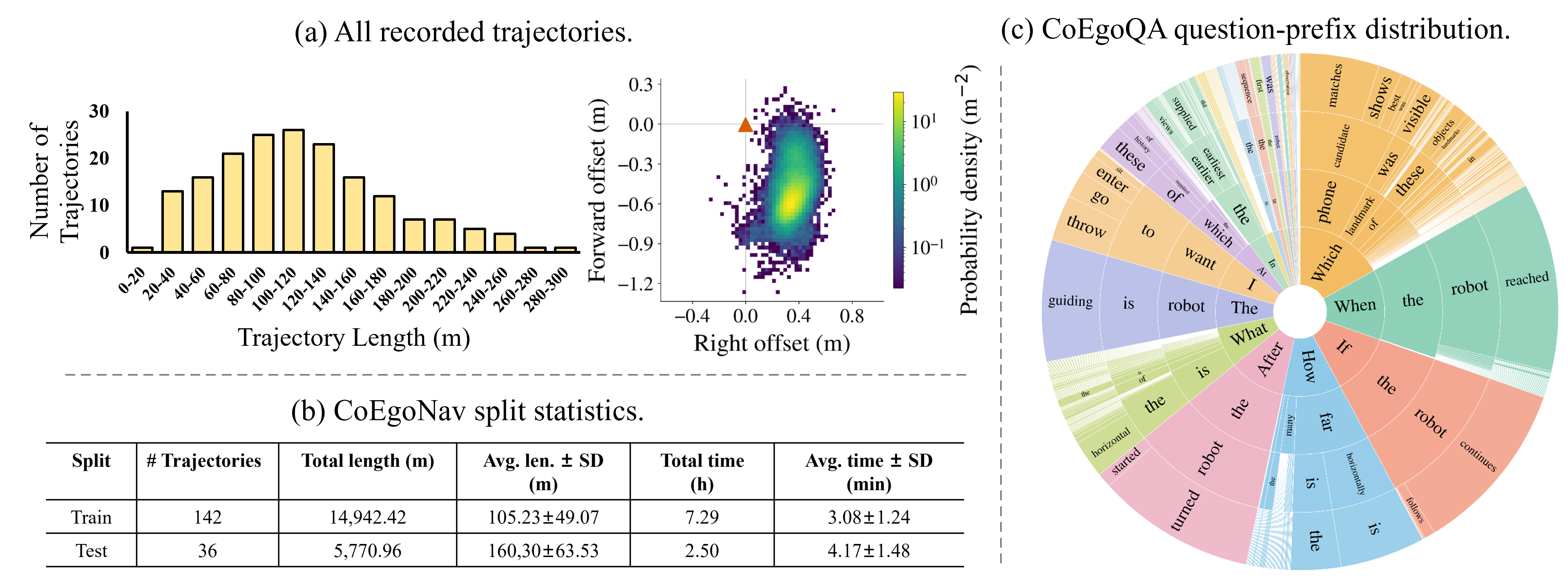}
    \vskip-2ex
    \caption{\textbf{Dataset statistics.}
(a) Distributions of trajectory lengths and Human-camera positions relative to the Dog camera across all recordings. The walker is instructed to remain approximately one step behind and slightly to the right of the robot~\cite{hwang2024towards}.
(b) CoEgoNav split statistics.
(c) The diversity of question prefixes in CoEgoQA.}
    \label{fig:statistics}
\end{figure*}

We collected $9.79$ hours of data with eight participants (four male and four female) across three European cities, comprising $178$ trajectories. Following a standard guide-dog walking configuration~\cite{hwang2024towards}, participants are instructed to walk approximately one step behind and slightly to the right of the robot. Fig.~\ref{fig:statistics} (a) shows the distributions of trajectory lengths and walker positions relative to the robot. The trajectories span \textit{streets} ($104$), \textit{campuses} ($57$), and \textit{parks} ($17$), under \textit{sunny} ($98$), \textit{cloudy} ($56$), and \textit{night} ($24$) conditions. Representative scenarios are illustrated in Fig.~\ref{fig:scenarios}.

\noindent\textbf{Ethics and privacy.}
The ethics has been approved by the university's Ethics Committee. Faces and license plates are automatically blurred in all images released and manually checked. Positions are released only in session-local metric frames, while accurate GPS positions will not be released.

\begin{figure}[t]
  \centering
  \includegraphics[width=\linewidth]{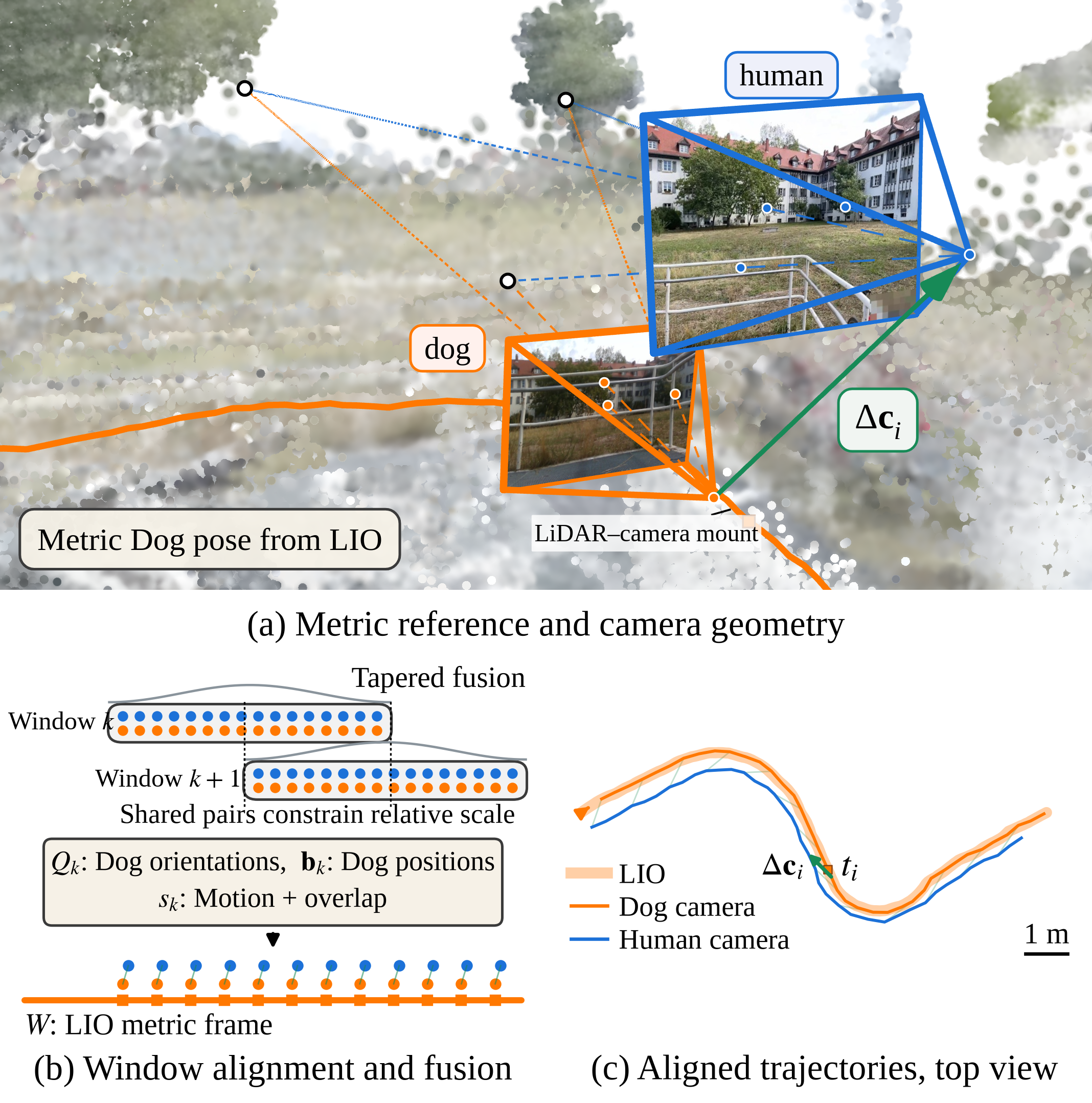}
  \caption{\textbf{Metric alignment of the two cameras.} (a) The LIO pose and
  mounting place the Dog camera; the aligned VGGT estimate places the Human
  camera, offset by $\Delta\mathbf c$. (b) VGGT windows
  are mapped to the LIO frame $W$; eight shared pairs constrain the relative scale. (c) Aligned trajectories, top view.}
  \label{fig:postprocessing_geometry}
  \vspace{-3mm}
\end{figure}

\subsection{Metric Trajectory Reconstruction}
\label{sec:pose}

\noindent\textbf{Metric reference.}
We reconstruct the Human and Dog camera trajectories in a shared metric frame (Fig.~\ref{fig:postprocessing_geometry} (a)). The LiDAR-inertial component of FAST-LIVO2~\cite{zheng2025fastlivo2} provides metric LiDAR poses, 
which are converted to Dog-camera poses using a fixed rigid-body transform determined by the LiDAR-camera mounting configuration, and temporally interpolated to the Dog-image timestamps. 
As the walker follows the robot through the harness and handle, the Human and Dog motions are temporally coupled but not rigidly related. We thus jointly reconstruct their trajectories from synchronized Human--Dog image pairs using VGGT-$\Omega$~\cite{wang2026vggtomega}, and align the resulting reconstruction to the metric Dog-camera trajectory obtained from LiDAR--inertial odometry.

\noindent\textbf{Window alignment.}
We apply VGGT-$\Omega$~\cite{wang2026vggtomega} to overlapping windows of up to 16 synchronized Human--Dog image pairs (up to 32 images), sampled at 2\,Hz with a stride of eight pairs (Fig.~\ref{fig:postprocessing_geometry} (b)). For each window, VGGT-$\Omega$ jointly reconstructs the Human- and Dog-camera poses in a local coordinate frame. We align this local reconstruction to the shared metric frame by matching the reconstructed Dog-camera poses with their corresponding metric estimates from LiDAR--inertial odometry. Specifically, the rotation $Q_k$ is estimated from the corresponding Dog-camera orientations, the scale $s_k$ from the Dog-camera centre trajectories, and the translation $\mathbf b_k$ by aligning their mean centres. For image pair $i$ in window $k$, the Human-camera centre is then transformed as
\begin{equation}
\mathbf{h}_i^{(k)}
=
s_k Q_k \tilde{\mathbf{h}}_i^{(k)}
+
\mathbf{b}_k,
\label{eq:window_alignment}
\end{equation}
where $\tilde{\mathbf{h}}_i^{(k)}$ and $\mathbf{h}_i^{(k)}$ denote the Human-camera centres before and after metric alignment, respectively. The same rotation is applied to the Human-camera orientations.

Windows with sufficient robot motion provide reliable initial metric-scale estimates through similarity fitting ~\cite{umeyama1991least}. We jointly optimize one scale per window over an overlap graph, following graph-based scale averaging~\cite{cui2015global}. This propagates metric scale to low-motion windows. Only windows connected to at least one reliable metric-scale anchor are retained.

\noindent\textbf{Trajectory fusion.}
We fuse overlapping Human-camera estimates using sine-squared tapering weights that favor the centre of each window and are normalized across all retained windows covering the same image.
The fused Human-camera centre $\mathbf{h}_i$ and the corresponding metric Dog-camera centre $\mathbf{d}_i$ define their relative position in the shared metric frame (Fig.~\ref{fig:postprocessing_geometry} (c)):
\begin{equation}
\Delta\mathbf{c}_i
=
\mathbf{h}_i-\mathbf{d}_i.
\label{eq:relative_position}
\end{equation}
These metric relative camera-position estimates characterize the spatial relationship between the Human and Dog views.
The reconstructed Human-camera poses support view-specific visibility and spatial annotations for CoEgoQA, while the metric Dog-camera trajectory provides waypoint supervision for CoEgoNav. 
Further details of window alignment, scale optimization, and trajectory fusion are provided in the supplementary material.

\subsection{CoEgoNav for Low-level Navigation}
\label{sec:coegonav}
Following CityWalker~\cite{liu2025citywalker}, we evaluate offline point-goal navigation by predicting five future 2D waypoints at one-second intervals. The prediction is conditioned on past RGB observations sampled at $1\,\mathrm{Hz}$, the corresponding robot positions, and a point goal. All positional inputs and predicted waypoints are represented in the horizontal plane relative to the robot's current position and heading. Ground-truth waypoints are derived from the reconstructed metric Dog-camera trajectory described in Sec.~\ref{sec:pose}. We use 142 trajectories (7.29 hours) from one city for training and 36 trajectories (2.50 hours) from the remaining two cities for cross-city testing. Fig.~\ref{fig:statistics}(b) summarizes the split statistics.

\subsection{CoEgoQA for High-level Reasoning}
\label{sec:coegoqa}

\noindent\textbf{QA taxonomy.} To evaluate MLLMs' ability to reason about human-centric navigation from complementary Human and Dog views, we construct \textbf{CoEgoQA}, a four-option, single-choice MCQ benchmark spanning \emph{past}, \emph{present}, and \emph{future} reasoning over recorded histories, current observations, and future navigation outcomes, respectively. The taxonomy brings together task themes studied in walking assistance, visual-spatial intelligence, and multi-view reasoning~\cite{ying2026mmwalk,yang2025thinkingspace,lin2025mmsivideo,peng2026seeingtogether}. \textbf{Present} tasks assess scene and object understanding (S1), spatial relations and approximate measurements (S2), and cross-view correspondence (C1). \textbf{Past} tasks evaluate objects, counts and local relations (M1), route actions and turn sequences (M2), landmarks (M3), and scene content anchored to earlier actions (M4)
, using histories of up to $60\,\mathrm{s}$. 
\textbf{Future} tasks query the passing order of visible landmarks (F1), the side and route distance of a target relevant to a given intention (F2), and the next action with its reason (F3). Future questions provide only the current image pair, with labels derived from the withheld recorded continuation. 

\noindent\textbf{Metadata extraction.} We extract route-relevant metadata through manual annotation and specialized models, which we then use to generate MCQs. Building on the metric poses in Sec.~\ref{sec:pose}, We detect \textit{static landmarks} using Grounding DINO~\cite{liu2024grounding}, segment the detected regions with SAM~2.1~\cite{ravi2024sam2}, and apply SegFormer~\cite{xie2021segformer} for semantic filtering. 
Faster R-CNN~\cite{ren2015faster} detects \textit{nearby people}, \textit{two-wheelers}, and \textit{vehicles} for subsequent 3D tracking. \textit{Actions} are segmented from odometry speed and yaw rate. \textit{Passability} is measured from maps, and \textit{stop reasons} are manually annotated. 
From these metadata, we derive three higher-level cues. For \textit{landmark visibility}, we project each mapped landmark into both camera views using the corresponding per-frame poses and check its range and map-based occlusion, yielding view-specific visibility labels. We identify \textit{passing events} as local minima in the horizontal robot--landmark distance along the LIO trajectory, which determine the landmark passing order used in M3 and F1. For \textit{pedestrian-signal states}, we classify detected signals as red or green based on the illuminated lamp color, providing evidence for the waiting and crossing decisions evaluated in F3. 
Together with the corresponding frames and task-specific instructions, these fact sheets guide GPT-6.1 Sol~\cite{openai2026gpt61sol} in generating questions, reference answers, and plausible distractors.

\noindent\textbf{MCQ generation and selection.} Following the generation protocol detailed in the supplementary material, we construct $2,525$ candidate questions, each with one reference answer and three plausible distractors. 
Inspired by prior work~\cite{wang2025lvbench, liu2026egoexomem}, we perform task-wise text-only filtering using GPT-5.4~\cite{openai2026gpt54} at temperatures of $0$ and $1$. Questions answered correctly at both temperatures are considered reliably answerable without visual input and are removed. Questions answered correctly at only one temperature are treated as potentially chance-correct, and a subset is randomly removed until the text-only accuracy at temperature $0$ for each task is at most $40\%$. This procedure retains $2,041$ questions: 654 Present questions (S1: 136, S2: 318, C1: 200), 773 Past questions (M1: 123, M2: 284, M3: 118, M4: 248), and 614 Future questions (F1: 280, F2: 153, F3: 181). Fig.~\ref{fig:statistics} (c) illustrates the diversity of question prefixes. 
All released MCQs were manually reviewed, with a correction rate of 2.7\%, mainly due to object counting, color misidentification, and affordance ambiguity. Two annotators independently answered 30 sampled questions per task, achieving 90.3\% agreement with reference answers and 87.0\% inter-annotator agreement (Cohen's $\kappa=0.83$). S2 showed the lowest reference agreement, primarily due to one annotator's systematic underestimation of distance.

\section{Experiment}
\label{sec:experiment}
\begin{table*}[t]
\centering
\small
\setlength{\tabcolsep}{4pt}
\renewcommand{\arraystretch}{1.1}
\caption{Performance of point-navigation models on the CoEgoNav test set.
Values are mean $\pm$ sample standard deviation over five seeds.}
\label{tab:multiseed_main_results}
\resizebox{\textwidth}{!}{%
\begin{tabular}{lllrrrrr}
\toprule
Model & View & Setting
& MAOE ($^\circ$)$\downarrow$
& AOE(5) ($^\circ$)$\downarrow$
& ADE (m)$\downarrow$
& FDE (m)$\downarrow$
& Arrival (\%)$\uparrow$ \\
\midrule
CityWalker~\cite{liu2025citywalker}
& Dog only& Zero-shot
& $6.81 \pm 0.00$ & $4.09 \pm 0.00$
& $0.246 \pm 0.000$ & $0.406 \pm 0.000$
& $92.7 \pm 0.0$ \\

CityWalker~\cite{liu2025citywalker}
& Dog only& Post-training
& $6.45 \pm 0.05$ & $3.81 \pm 0.04$
& $0.215 \pm 0.008$ & $0.345 \pm 0.012$
& $\mathbf{93.3} \pm 0.1$ \\

\rowcolor{gray!15}
CityWalker~\cite{liu2025citywalker}
& Human + Dog & Post-training (concat + linear)
& $\mathbf{6.31} \pm 0.03$ & $\mathbf{3.65} \pm 0.05$
& $\mathbf{0.202} \pm 0.005$ & $\mathbf{0.325} \pm 0.008$
& $93.2 \pm 0.2$ \\

\rowcolor{gray!15}
CityWalker~\cite{liu2025citywalker}
& Human + Dog & Post-training (gated fusion)
& $\mathbf{6.31} \pm 0.03$ & $3.68 \pm 0.05$
& $0.203 \pm 0.004$ & $0.329 \pm 0.008$
& $93.2 \pm 0.2$ \\
\midrule
NoMaD~\cite{sridhar2024nomad}
& Dog only& Zero-shot
& $22.83 \pm 0.05$ & $21.65 \pm 0.05$
& $1.039 \pm 0.001$ & $1.886 \pm 0.002$
& $67.1 \pm 0.0$ \\

NoMaD~\cite{sridhar2024nomad}
& Dog only& Post-training
& $9.32 \pm 0.69$ & $7.15 \pm 0.69$
& $0.441 \pm 0.058$ & $0.764 \pm 0.096$
& $71.0 \pm 0.9$ \\

\rowcolor{gray!15}
NoMaD~\cite{sridhar2024nomad}
& Human + Dog & Post-training (concat + linear)
& $8.57 \pm 0.12$ & $\mathbf{6.57} \pm 0.13$
& $0.389 \pm 0.012$ & $0.676 \pm 0.020$
& $70.6 \pm 1.0$ \\

\rowcolor{gray!15}
NoMaD~\cite{sridhar2024nomad}
& Human + Dog & Post-training (gated fusion)
& $\mathbf{8.55} \pm 0.44$ & $6.58 \pm 0.48$
& $\mathbf{0.384} \pm 0.022$ & $\mathbf{0.667} \pm 0.040$
& $\mathbf{71.2} \pm 1.0$ \\
\bottomrule
\end{tabular}%
}
\end{table*}
\begin{table*}[t]
\centering
\caption{Per-category MLLM accuracy (\%) across different input views and human reference-answer agreement on CoEgoQA.}
\label{tab:benchmark_results}
\begingroup
\small
\setlength{\tabcolsep}{3pt}
\renewcommand{\arraystretch}{1.0}
\begin{tabularx}{\textwidth}{
    >{\raggedright\arraybackslash}p{0.2\textwidth}
    l
    *{10}{>{\centering\arraybackslash}X}
    l
}
\toprule
& & \multicolumn{4}{c}{Past}
  & \multicolumn{3}{c}{Present}
  & \multicolumn{3}{c}{Future} & \\
\cmidrule(lr){3-6}
\cmidrule(lr){7-9}
\cmidrule(lr){10-12}
Model & Input
& M1 & M2 & M3 & M4
& S1 & S2 & C1
& F1 & F2 & F3 & Mean \\
\midrule
Gemini-3.1-Flash-Lite~\cite{google2026gemini31flashlite} & Text only
& 22.8 & 32.0 & 26.3 & 29.8
& 22.8 & 36.8 & 24.5
& 36.1 & 28.8 & 32.0 & 29.2 \\
Gemini-3.1-Flash-Lite~\cite{google2026gemini31flashlite}& Dog only
& 54.5 & \textbf{43.0} & 41.5 & 68.1
& 63.2 & 40.6 & 23.5
& \textbf{47.1} & 52.3 & \textbf{55.8} & 49.0 \\
\rowcolor{gray!15}
Gemini-3.1-Flash-Lite~\cite{google2026gemini31flashlite} & Human + Dog
& \textbf{76.4} & 40.5 & \textbf{74.6} & \textbf{73.0}
& \textbf{80.9} & \textbf{49.7} & \textbf{60.5}
& \textbf{47.1} & \textbf{58.8} & 54.7
& \textbf{61.6}\benchmarkgain{+12.6} \\
\midrule
Qwen3-VL-8B~\cite{yang2025qwen3} & Text only
& 12.2 & 26.4 & 16.9 & 31.0
& 21.3 & 25.8 & 21.5
& 31.8 & 24.2 & 35.9 & 24.7 \\
Qwen3-VL-8B~\cite{yang2025qwen3} & Dog only
& 25.2 & 33.8 & 29.7 & 68.1
& 49.3 & 39.3 & 20.5
& 38.6 & 32.7 & 41.4 & 37.9 \\
\rowcolor{gray!15}
Qwen3-VL-8B~\cite{yang2025qwen3} & Human + Dog
& \textbf{52.8} & \textbf{35.2} & \textbf{60.2} & \textbf{79.0}
& \textbf{66.2} & \textbf{46.2} & \textbf{39.0}
& \textbf{45.7} & \textbf{38.6} & \textbf{51.9}
& \textbf{51.5}\benchmarkgain{+13.6} \\
\midrule

InternVL3.5-8B~\cite{wang2025internvl3} & Text only
& 11.4 & 22.2 & 13.6 & 30.6
& 16.9 & 32.1 & 21.5
& 30.4 & 31.4 & 29.3 & 23.9 \\
InternVL3.5-8B~\cite{wang2025internvl3} & Dog only
& 26.0 & \textbf{35.6} & 31.4 & 67.3
& 46.3 & 30.8 & 22.5
& 34.3 & 32.7 & 33.1 & 36.0 \\
\rowcolor{gray!15}
InternVL3.5-8B~\cite{wang2025internvl3} & Human + Dog
& \textbf{38.2} & 32.7 & \textbf{53.4} & \textbf{75.0}
& \textbf{58.1} & \textbf{35.2} & \textbf{37.0}
& \textbf{38.6} & \textbf{41.8} & \textbf{37.0}
& \textbf{44.7}\benchmarkgain{+8.7} \\
\midrule

Qwen3.5-9B~\cite{team2026qwen3} & Text only
& 16.3 & 25.7 & 14.4 & 30.2
& 21.3 & 36.2 & 20.0
& 32.1 & 23.5 & 26.0 & 24.6 \\
Qwen3.5-9B~\cite{team2026qwen3}& Dog only
& 44.7 & \textbf{46.8} & 44.1 & 68.5
& 56.6 & 42.1 & 19.0
& 38.6 & 44.4 & 40.3 & 44.5 \\
\rowcolor{gray!15}
Qwen3.5-9B~\cite{team2026qwen3} & Human + Dog
& \textbf{69.1} & 41.9 & \textbf{71.2} & \textbf{77.8}
& \textbf{75.7} & \textbf{43.4} & \textbf{29.0}
& \textbf{51.4} & \textbf{50.3} & \textbf{44.2}
& \textbf{55.4}\benchmarkgain{+10.9} \\
\midrule

Molmo2-8B~\cite{clark2026molmo2} & Text only
& 13.8 & 23.6 & 16.1 & 35.9
& 22.1 & 24.2 & 18.5
& 23.2 & 26.1 & 28.7 & 23.2 \\
Molmo2-8B~\cite{clark2026molmo2} & Dog only
& 26.0 & \textbf{30.3} & 32.2 & 69.8
& 52.9 & 31.8 & 23.0
& 25.0 & 33.3 & 34.3 & 35.9 \\
\rowcolor{gray!15}
Molmo2-8B~\cite{clark2026molmo2} & Human + Dog
& \textbf{35.0} & 27.8 & \textbf{42.4} & \textbf{75.0}
& \textbf{64.0} & \textbf{34.3} & \textbf{34.0}
& \textbf{31.8} & \textbf{40.5} & \textbf{47.0}
& \textbf{43.2}\benchmarkgain{+7.3} \\
\midrule

MiniCPM-V-4.5~\cite{yu2025minicpmv45cookingefficient} & Text only
& 21.1 & 16.5 & 21.2 & 37.5
& 30.9 & 26.7 & 23.5
& 29.3 & 26.1 & 23.2 & 25.6 \\
MiniCPM-V-4.5~\cite{yu2025minicpmv45cookingefficient} & Dog only
& 26.0 & 32.4 & 28.8 & 59.7
& 49.3 & 31.1 & 19.5
& 31.8 & 41.2 & 45.3 & 36.5 \\
\rowcolor{gray!15}
MiniCPM-V-4.5~\cite{yu2025minicpmv45cookingefficient} & Human + Dog
& \textbf{40.7} & \textbf{34.9} & \textbf{43.2} & \textbf{62.1}
& \textbf{66.9} & \textbf{36.5} & \textbf{27.0}
& \textbf{37.5} & \textbf{43.1} & \textbf{45.9}
& \textbf{43.8}\benchmarkgain{+7.3} \\
\midrule

Gemma-4-12B~\cite{team2026gemma} & Text only
& 22.0 & 26.1 & 16.9 & 23.4
& 26.5 & 33.6 & 20.5
& 34.6 & 29.4 & 30.4 & 26.3 \\
Gemma-4-12B~\cite{team2026gemma} & Dog only
& 32.5 & \textbf{34.5} & 34.7 & 60.5
& 52.9 & 39.9 & 21.0
& 41.8 & 35.9 & 37.6 & 39.1 \\
\rowcolor{gray!15}
Gemma-4-12B~\cite{team2026gemma} & Human + Dog
& \textbf{53.7} & 31.3 & \textbf{60.2} & \textbf{66.5}
& \textbf{75.0} & \textbf{40.3} & \textbf{49.0}
& \textbf{50.0} & \textbf{38.6} & \textbf{52.5}
& \textbf{51.7}\benchmarkgain{+12.6} \\
\midrule

Human&Human + Dog
&95.0&90.0&100.0&88.3&88.3&71.7&91.7&90.0&96.7&91.7&90.3\\
\bottomrule
\end{tabularx}
\endgroup
\vspace{-3mm}

\end{table*}

\subsection{Implementation Details}
Experiments on both benchmarks run on nodes equipped with four NVIDIA A100 GPUs each. Point-navigation post-training follows CityWalker~\cite{liu2025citywalker}, using ten epochs, batch size 16, and AdamW with a learning rate of $5\times10^{-5}$, weight decay $10^{-2}$, and cosine decay.

\noindent\textbf{Models.}
For CoEgoNav, we evaluate NoMaD~\cite{sridhar2024nomad} and CityWalker under zero-shot, single-view post-training, and two dual-view post-training settings. Both models encode synchronized views with a shared visual encoder and fuse their tokens at each timestep through concatenation followed by a linear projection or channel-wise gating before the original Transformer. For transferability experiments involving CityWalker data, we duplicate its single-camera images to form dual-view inputs. For CoEgoQA, we evaluate one proprietary MLLM~\cite{google2026gemini31flashlite} and six open-weight MLLMs~\cite{yang2025qwen3,wang2025internvl3,team2026qwen3,clark2026molmo2,yu2025minicpmv45cookingefficient,team2026gemma} zero-shot on CoEgoQA with Text only, Dog only, and Human + Dog inputs. Since the robot is the agent executing navigation actions, we use Dog-only rather than Human-only inputs as the single-view baseline in both benchmarks. The Human view provides complementary observations to account for the walker's surroundings and safety.

\noindent\textbf{Evaluation metrics.}
For CoEgoNav, we follow CityWalker to report mean maximum bearing error (MAOE), fifth-waypoint bearing error (AOE(5)), and average/final displacement errors (ADE/FDE) over five future waypoints at 1\,Hz, together with offline arrival-classification accuracy. Results are reported as mean $\pm$ sample standard deviation over five seeds. CoEgoQA reports per-category accuracy and the unweighted mean across ten categories.
\subsection{Results}
We evaluate point navigation models on CoEgoNav and MLLMs on CoEgoQA under different input-view settings to assess the benefits of dual-view observations for navigation accuracy and multimodal reasoning. We further conduct cross-dataset transfer experiments on CityWalker~\cite{liu2025citywalker} to assess the utility of our data for learning generalizable navigation models.
\begin{table*}[t]
\centering
\footnotesize
\setlength{\tabcolsep}{4pt}
\renewcommand{\arraystretch}{1.0}
\caption{Cross-dataset transferability of NoMaD~\cite{sridhar2024nomad} and the gain from dual-view inputs.}
\label{tab:multiseed_transfer_nomad}
\resizebox{\textwidth}{!}{%
\begin{tabular}{@{}llcccccc@{}}
\toprule
& & \multicolumn{3}{c}{Test on CoEgoNav \textbf{(ours)}}
  & \multicolumn{3}{c}{Test on CityWalker~\cite{liu2025citywalker}} \\
\cmidrule(lr){3-5}\cmidrule(lr){6-8}
Post-training data
& View
& MAOE$\downarrow$ & ADE$\downarrow$ & FDE$\downarrow$
& MAOE$\downarrow$ & ADE$\downarrow$ & FDE$\downarrow$ \\
\midrule
None (zero-shot) & Dog only
& $22.83 \pm 0.05$ & $1.04 \pm 0.00$ & $1.89 \pm 0.00$
& $13.04 \pm 0.01$ & $0.80 \pm 0.00$ & $1.27 \pm 0.00$ \\
\midrule
CityWalker~\cite{liu2025citywalker} & Dog only
& $12.50 \pm 0.91$ & $0.72 \pm 0.03$ & $1.25 \pm 0.07$
& $12.74 \pm 0.30$ & $0.80 \pm 0.02$ & $1.26 \pm 0.03$ \\
\rowcolor{gray!15}
CityWalker~\cite{liu2025citywalker}
& Human + Dog
& $10.35 \pm 1.01$ & $0.64 \pm 0.05$ & $1.12 \pm 0.08$
& $12.86 \pm 0.54$ & $0.82 \pm 0.01$ & $1.28 \pm 0.01$ \\
\midrule
CoEgoNav \textbf{(ours)} & Dog only
& $9.32 \pm 0.69$ & $0.44 \pm 0.06$ & $0.76 \pm 0.10$
& $12.43 \pm 0.23$ & $0.76 \pm 0.01$ & $1.19 \pm 0.02$ \\
\rowcolor{gray!15}
CoEgoNav \textbf{(ours)}
& Human + Dog
& $\mathbf{8.55} \pm 0.44$
& $\mathbf{0.38} \pm 0.02$
& $\mathbf{0.67} \pm 0.04$
& $\mathbf{12.35} \pm 0.13$
& $\mathbf{0.76} \pm 0.01$
& $\mathbf{1.17} \pm 0.01$ \\
\midrule
CoEgoNav \textbf{(ours)} + CityWalker~\cite{liu2025citywalker}& Dog only
& $9.44 \pm 0.62$ & $0.47 \pm 0.05$ & $0.82 \pm 0.07$
& $12.69 \pm 0.28$ & $0.79 \pm 0.03$ & $1.22 \pm 0.05$ \\
\rowcolor{gray!15}
CoEgoNav \textbf{(ours)} + CityWalker~\cite{liu2025citywalker}
& Human + Dog
& $8.56 \pm 0.32$ & $0.42 \pm 0.03$ & $0.73 \pm 0.05$
& $12.58 \pm 0.30$ & $0.77 \pm 0.02$ & $1.21 \pm 0.03$ \\
\bottomrule
\end{tabular}%
}

\end{table*}

\noindent\textbf{Point navigation on CoEgoNav.}
Table~\ref{tab:multiseed_main_results} demonstrates the effectiveness of CoEgoNav for adapting point navigation models to the robotic guide-dog setting. With Dog-only inputs, post-training reduces NoMaD's ADE from $1.039$ to $0.441$\,m and CityWalker's from $0.246$ to $0.215$\,m. Incorporating the Human view further improves trajectory prediction. NoMaD with gated fusion achieves an ADE of $0.384$\,m and an FDE of $0.667$\,m, corresponding to reductions of $12.9\%$ and $12.7\%$ over single-view post-training. CityWalker also benefits, with concat+linear fusion reducing ADE from $0.215$ to $0.202$\,m and FDE from $0.345$ to $0.325$\,m. These consistent improvements across both fusion methods and navigation architectures highlight the complementary value of the Human view for trajectory prediction beyond Dog-only observations.

\begin{figure}
    \centering
    \includegraphics[width=\linewidth]{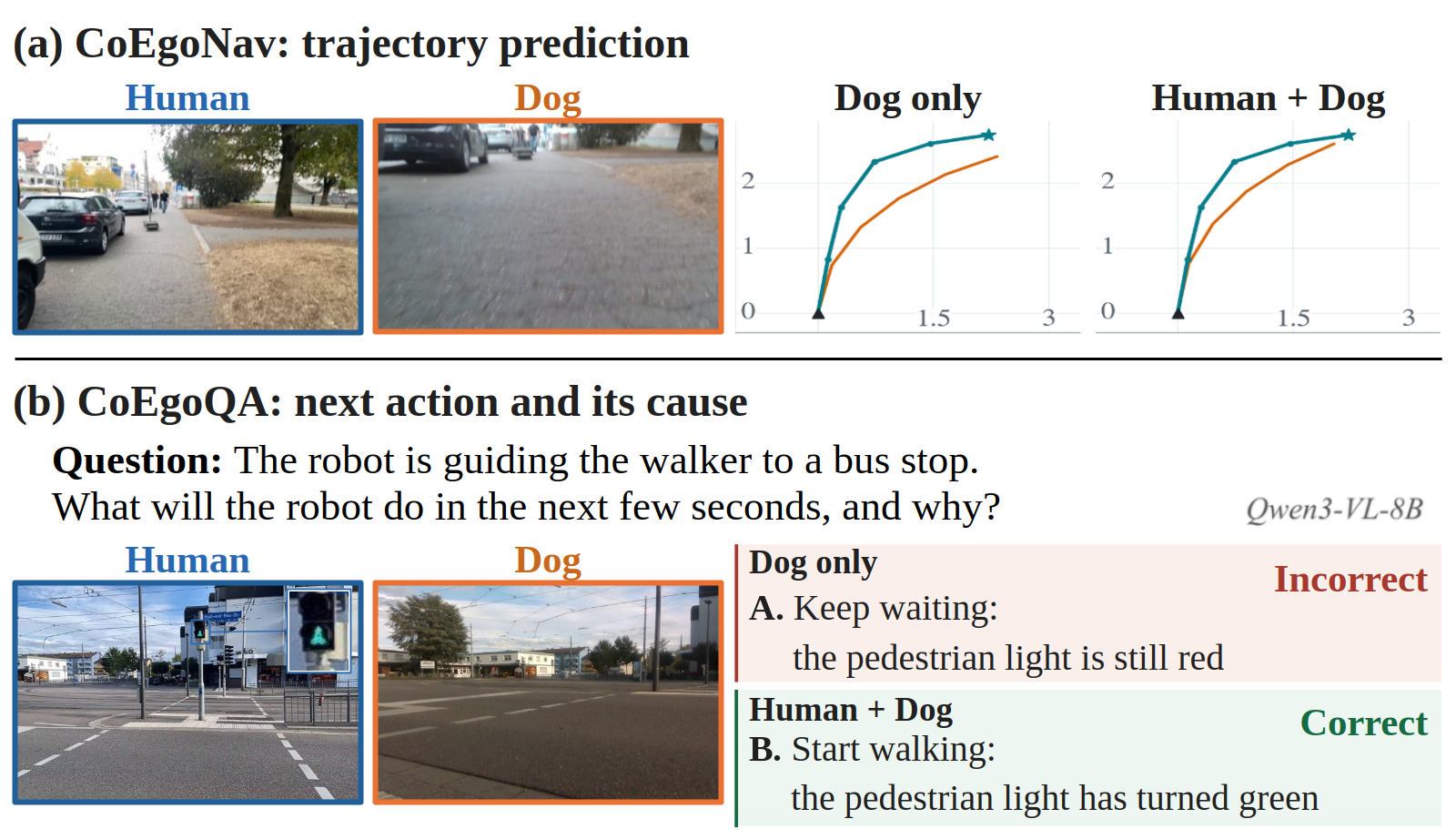}
    \caption{\textbf{Two qualitative examples from CoEgoNav and CoEgoQA.}
    We compare Dog-only and Human + Dog inputs for
    (a) point navigation with CityWalker~\cite{liu2025citywalker} model on CoEgoNav and
    (b) reasoning about whether the robot will proceed or wait with Qwen3-VL~\cite{yang2025qwen3} on CoEgoQA.}
    \label{fig:case}
    \vspace{-2mm}

\end{figure}
\noindent\textbf{High-level reasoning on CoEgoQA.}
Table~\ref{tab:benchmark_results} shows that Human + Dog inputs improve mean accuracy over Dog-only inputs by $7.3$--$13.6$ percentage points across all seven MLLMs. Gemini-3.1-Flash-Lite achieves the highest mean accuracy of $61.6\%$, while Qwen3.5-9B leads the open-weight models at $55.4\%$. Compared with Text-only means of $23.2\%$--$29.2\%$, visual inputs substantially improve performance. The benefits extend beyond explicit cross-view correspondence: excluding C1, all models still gain $6.9$--$13.1$ points across the remaining tasks. Scene and landmark memory also benefit consistently, with improvements of $9.0$--$27.6$ points on M1 and $10.2$--$33.1$ points on M3. These results show that the Human view provides useful evidence for recalling previously observed scenes and landmarks, in addition to supporting cross-view matching. However, M2 accuracy decreases for five of the seven MLLMs with Human + Dog inputs, including declines from $46.8\%$ to $41.9\%$ for Qwen3.5-9B and from $43.0\%$ to $40.5\%$ for Gemini-3.1-Flash-Lite. This suggests that current MLLMs may struggle to establish temporal correspondences across views when recalling route actions and turn sequences.

\noindent\textbf{Cross-dataset transfer.}
Table~\ref{tab:multiseed_transfer_nomad} shows that the benefits of CoEgoNav extend to an external navigation benchmark~\cite{liu2025citywalker}. With gated fusion, NoMaD post-trained on CoEgoNav achieves $12.35^\circ$ MAOE and $0.76$\,m ADE on CityWalker, improving upon the $12.86^\circ$ and $0.82$\,m obtained after post-training on CityWalker data. The same comparison on CoEgoNav yields reductions from $10.35^\circ$ to $8.55^\circ$ in MAOE and from $0.64$ to $0.38$\,m in ADE.
Among the evaluated training-data settings, CoEgoNav-only post-training achieves the lowest mean errors on both test sets, including compared with joint post-training on both datasets. These results support CoEgoNav as an effective training resource for learning navigation models that generalize beyond its collection domain.

\noindent\textbf{Case study.}
Fig.~\ref{fig:case} illustrates the effect of the Human view on trajectory prediction and navigation reasoning. In the CoEgoNav example, the dual-view prediction with CityWalker~\cite{liu2025citywalker} follows the recorded trajectory more closely than the Dog-only prediction. In the CoEgoQA example, the Human view reveals the green pedestrian signal. With both views, Qwen3-VL-8B~\cite{yang2025qwen3} correctly predicts that the robot will start walking, whereas Dog-only input leads to an incorrect prediction of continued waiting.

Complete cross-dataset transfer results, CoEgoQA results with chain-of-thought prompting, and additional qualitative results are provided in the supplementary material. Duplicated-view controls on CoEgoNav show that the gains in trajectory prediction come from the additional Human view rather than merely from increased parameter count.

\section{Conclusion}
We introduce CoEgoGuide, to our knowledge, the first real-world dataset of paired human and robot egocentric views focused on handler safety in robotic guide-dog navigation. Building a recording platform that emulates guide-dog travel, we construct CoEgoNav for low-level trajectory prediction and CoEgoQA for high-level reasoning. Experiments show that incorporating the Human view improves both tasks, while cross-dataset evaluation demonstrates transferability beyond our collection setting. These findings highlight the value of complementary perspectives for developing robotic guide dogs that account for both the robot and its handler.

\noindent\textbf{Limitations and Future Work.}
Our current benchmarks focus on offline evaluation. Building on our findings, future work could develop a simulation framework that unifies navigation and reasoning to enable closed-loop evaluation and development of human-aware robotic guide dogs. When paired recordings are scarce or Human-view observations are unavailable, world models could generate plausible human perspectives from robot observations and simulate how navigation decisions affect the walker. Such models could enrich training data, reduce reliance on wearable sensing, and support robotic guide dogs that anticipate hazards and explicitly account for the walker's safety.
\section*{LLM Usage Statement}
In this work, we  generative AI tools to aid and polish the writing of the manuscript.
We have reviewed and revised all AI-assisted text and verified the technical content and citations.
We take responsibility for the final content of this work, including text and claims produced with the aid of generative AI.
\section*{Acknowledgments}
This work was supported in part by the Ministry of Science, Research and the Arts of Baden-W\"urttemberg (MWK) through the Cooperative Graduate School Accessibility through AI-based Assistive Technology (KATE) under Grant BW6-03, the pilot program Core-Informatics of the Helmholtz Association (HGF), and the Karlsruhe House of Young Scientists (KHYS). We acknowledge the support of the Helmholtz Association Initiative and Networking Fund through the HAICORE@KIT partition. We gratefully acknowledge the computing resources provided by the National High-Performance Computing Center at KIT (NHR@KIT) on the HoreKa supercomputer, supported by the Federal Ministry of Research, Technology and Space and the Ministry of Science, Research and the Arts of Baden-W\"urttemberg. HoreKa is partly funded by the German Research Foundation (DFG).
{
    \small
    \bibliographystyle{ieeenat_fullname}
    \bibliography{main}
}

\appendix
\setcounter{figure}{0}
\setcounter{table}{0}
\setcounter{equation}{0}

\renewcommand{\thefigure}{S\arabic{figure}}
\renewcommand{\thetable}{S\arabic{table}}
\renewcommand{\theequation}{S\arabic{equation}}
\providecommand{\lrp}[1]{{\color{red}#1}}
\renewcommand{\thesection}{\Alph{section}}

\clearpage
\setcounter{page}{1}
\maketitlesupplementary
\section{Data Collection and Reconstruction}

\subsection{Recording Details}
\label{sec:supp_recording}

\noindent\textbf{Sensors and mounting.}
The Unitree Go2 quadruped robot's body coordinate frame has $x$ forward, $y$ left, and $z$ up. In this frame, the Livox Mid-360 LiDAR is mounted at $(0.187,0,0.080)$\,m with a $+13^{\circ}$ rotation about $y$. We use FAST-LIVO2~\cite{zheng2025fastlivo2} for LiDAR-inertial odometry (LIO), with visual updates disabled. LIO runs in the coordinate frame of the LiDAR's internal IMU. The RealSense D435i stereo RGB-D camera is mounted on the quadruped's centreline, $0.20$\,m ahead of and $0.01$\,m below the LiDAR. Its aligned RGB and depth streams are $640\times480$ pixels. Its RGB intrinsics are the RealSense factory values recorded in the ROS~2 bags. The smartphone records $1920\times1440$ RGB video and $320\times240$ depth. We also record GNSS positions from an external u-blox ZED-F9P receiver, with correction data delivered via NTRIP. Table~\ref{tab:supp_sensor_rates} summarizes the nominal and measured sensor rates.

\noindent\textbf{Teleoperation and recording.}
An ESP32 joystick sends 20\,Hz velocity and posture commands over USB. The quadruped's onboard computer and the host laptop connect to the smartphone's Wi-Fi hotspot. The ROS~2 bags retain joystick states, commands, and button events. Sensor streams from the quadruped are stored in an onboard ROS~2 bag, while the host laptop records phone streams and synchronization events under the same session identifier. The phone also retains its original RGB video, timestamps, depth, IMU, GPS, and intrinsics.

\noindent\textbf{Coverage and protocol.}
The curated dataset comprises 178 sessions totaling 9.79\,h of sensor recordings. Valid LIO trajectories cover 20.7\,km and yield 59,064 Human-Dog frame pairs at 2\,Hz. Sessions have a median duration of 187\,s (range 53-442\,s) and a median route length of 113\,m (range 15-286\,m). The mean speed, including stops, is 0.62\,m/s. Based on LIO, the quadruped spends 78.5\% of the time walking forward, 16.2\% standing, 4.8\% turning, and 0.5\% rotating in place.

Eight sighted participants (four female and four male) collected the data. Each participant wore a chest-mounted smartphone and controlled the quadruped using a handle-mounted joystick while walking approximately one step behind and slightly to its right. No blind or low-vision participants or guide-dog users were involved. The recordings therefore represent walking-assistance scenarios simulated by sighted participants.

\noindent\textbf{Clocks and frame pairing.}
The host laptop synchronizes the quadruped's clock using \texttt{chrony}. At the start of each recording, the robot-clock offset has a median absolute value of 0.2\,ms (95th percentile 2.0\,ms). For each Dog frame sampled at 2\,Hz, we select the nearest Human frame using an initial constant phone-clock offset, retaining pairs within 50\,ms. A subsequent time-varying estimate based on two-way messages at 1\,Hz refines the capture-time differences without changing the selected pairs. Of the 59,064 frame pairs, 58,853 have a supported offset estimate and are considered synchronized. Cross-view correspondence questions (C1) use only pairs with a recomputed absolute capture-time difference of at most 50\,ms.
\begin{table}[t]
\centering
\caption{\textbf{Sensor rates (Hz).}
Nominal denotes the configured rate. Session rates equal message count divided by the first-to-last timestamp span, using presentation timestamps for Human video. Median and 5th percentile are computed over sessions containing each stream. Smartphone video and depth fall below nominal because of dropped frames.}
\label{tab:supp_sensor_rates}
\footnotesize
\setlength{\tabcolsep}{3pt}
\begin{tabular}{@{}lrrr@{}}
\toprule
Stream & Nominal & Median & 5th pct. \\
\midrule
Dog colour / aligned depth & 15  & 15.0  & 14.1  \\
LiDAR                      & 10  & 10.0  & 9.8   \\
LiDAR IMU                  & 200 & 200.0 & 195.1 \\
GNSS                       & 1   & 1.0   & 1.0   \\
Robot state                & 20  & 20.0  & 19.6  \\
Joystick                   & 20  & 20.0  & 19.8  \\
Human video                & 30  & 28.9  & 23.1  \\
Human depth                & 30  & 26.3  & 17.2  \\
Human IMU                  & 50  & 50.5  & 50.4  \\
\bottomrule
\end{tabular}
\end{table}
\subsection{Metric Camera-Pose Reconstruction}
\label{sec:supp_metric_poses}

We use $W$ to denote a recording-specific metric world frame and $L$ for the LiDAR frame. The Dog- and Human-camera optical frames are denoted by $C_d$ and $C_h$, respectively. As the two cameras are not rigidly connected, we do not assume a fixed transformation between them.

\noindent\textbf{LiDAR-inertial reference.}
We use FAST-LIVO2~\cite{zheng2025fastlivo2} with visual updates disabled to obtain the LiDAR-inertial odometry (LIO) trajectory. After converting the estimated poses to the LiDAR reference frame, we compute the Dog-camera poses using the nominal LiDAR-to-camera
extrinsics:
\begin{equation}
\begin{aligned}
\mathbf R_{WC_d}(t)
&=\mathbf R_{WL}(t)\mathbf R_{LC_d},\\
\mathbf d^W(t)
&=\mathbf l^W(t)+
\mathbf R_{WL}(t)\mathbf t_{LC_d}.
\end{aligned}
\label{eq:supp_robot_pose}
\end{equation}
Here, $\mathbf R_{AB}$ denotes the rotation from frame $B$ to frame $A$, $\mathbf l^W(t)$ is the LiDAR position in $W$, and $\mathbf t_{LC_d}$ is the camera offset expressed in the LiDAR frame. We interpolate translations linearly and rotations using spherical linear interpolation (SLERP) at each Dog-image timestamp. Images outside the LIO trajectory interval are excluded.

\noindent\textbf{Window reconstruction and orientation.} VGGT-$\Omega$~\cite{wang2026vggtomega} reconstructs camera geometry from windows of up to 16 consecutive Human-Dog frame pairs, with a stride of eight pairs. At 2\,Hz, each full window spans approximately 7.5\,s. Windows are split when consecutive valid pairs are separated by more than 2\,s. Shorter windows at segment boundaries are retained only if they contain at least eight valid pairs. The overlap provides shared observations for aligning consecutive local reconstructions.

We invert the predicted world-to-camera extrinsics to recover camera centres and orientations in each window-local coordinate frame $V_k$. For the valid pair indices $\mathcal I_k$, we align the reconstructed Dog-camera orientations with their LIO references:
\begin{equation}
\mathbf Q_k=
\Pi_{\mathrm{SO}(3)}\!\left(
\sum_{i\in\mathcal I_k}
\mathbf R_{WC_d}(t_i^d)
\mathbf R_{V_kC_d,i}^{\mathsf T}
\right),
\label{eq:supp_window_rotation}
\end{equation}
where $t_i^d$ denotes the Dog-image timestamp on the quadruped's clock, and $\Pi_{\mathrm{SO}(3)}$ projects a matrix onto its nearest proper rotation in the special orthogonal group $\mathrm{SO}(3)$.

\noindent\textbf{Metric scale across overlapping windows.}
For windows spanning at least $2$\,m of quadruped motion, similarity alignment between reconstructed Dog-camera centres and their LIO references provides an initial metric-scale estimate $\tilde s_k$ and an alignment residual~\cite{umeyama1991least}. Windows with an alignment root mean square error (RMSE) above $0.15$\,m are excluded as metric anchors. Because low-motion windows cannot reliably recover metric scale independently, we use shared observations between overlapping windows to establish relative-scale constraints $\rho_{ab}$. Valid overlap constraints require at least four shared frame pairs.

We optimize the log-scales $z_k=\log s_k$ by minimizing
\begin{equation}
\begin{aligned}
\min_{\{z_k\}}\;&
\sum_{k\in\mathcal A}\alpha_k
(z_k-\log\tilde s_k)^2\\
&+\sum_{(a,b)\in\mathcal E}\beta_{ab}
(z_b-z_a-\log\rho_{ab})^2,
\end{aligned}
\label{eq:supp_scale_graph}
\end{equation}
where $\mathcal A$ contains windows satisfying the motion and alignment-error thresholds, and $\mathcal E$ contains valid overlap constraints. The weights $\alpha_k$ and $\beta_{ab}$ control the contributions of metric anchors and relative-scale constraints, respectively. Only windows connected to at least one metric anchor are retained.

\noindent\textbf{Metric Human-camera reconstruction.}
Each retained window is aligned to the metric world frame using its rotation $\mathbf Q_k$, scale $s_k=\exp(z_k)$, and translation $\mathbf b_k$. The translation aligns the centroids of the reconstructed
Dog-camera centres and their LIO references. The metric Human-camera centre is
\begin{equation}
\mathbf h_i^{(k)}
=s_k\mathbf Q_k\tilde{\mathbf h}_i^{(k)}
+\mathbf b_k,
\label{eq:supp_human_pose}
\end{equation}
where $\tilde{\mathbf h}_i^{(k)}$ and $\mathbf h_i^{(k)}$ denote the Human-camera centres before and after metric alignment, respectively. The same rotation $\mathbf Q_k$ is applied to the Human-camera orientation.

\noindent\textbf{Trajectory fusion and released offsets.}
We fuse overlapping Human-camera estimates using tapering weights $\sin^2\!\big(\pi(j+\tfrac12)/n_k\big)$, where $j$ is the zero-based pair index within a window of $n_k$ pairs. The weights emphasize the centre of each window and are normalized across windows covering the same pair. Camera centres are averaged using these weights, while rotations are fused through weighted projection onto $\mathrm{SO}(3)$.

The fused Human-camera centre $\mathbf h_i$ and the corresponding LIO-derived Dog-camera centre $\mathbf d_i$ define their relative displacement:
\begin{equation}
\Delta\mathbf c_i=\mathbf h_i-\mathbf d_i.
\label{eq:supp_released_offset}
\end{equation}
The forward direction follows the horizontal projection of the Dog camera's optical axis, while the left direction is the corresponding left-pointing horizontal perpendicular. The up direction follows the world vertical. These reconstructed relative displacements serve as visual pseudo-labels and remain available during quadruped stops when the corresponding windows are connected to a metric anchor.

\clearpage
\section{CoEgoNav Benchmark}

\subsection{Extending Models to Dual-View Inputs}

Our primary contribution is the paired-view dataset.
We therefore adopt simple dual-view extensions of existing
Transformer-based navigation models~\cite{sridhar2024nomad,liu2025citywalker}
to evaluate the benefits of paired Human and Dog observations
with minimal architectural modifications.

Let $\mathbf I_t^d$ and $\mathbf I_t^h$ denote the Dog-view
and Human-view images at observation time $t\in\{1,\ldots,T\}$.
Both views share the original observation encoder $E_\theta$:
\begin{equation}
\begin{aligned}
\mathbf d_t &= P_d E_\theta(\mathbf I_t^d),\\
\mathbf h_t &= P_h E_\theta(\mathbf I_t^h).
\end{aligned}
\label{eq:native_view_tokens}
\end{equation}
Each image produces one visual token in $\mathbb R^D$.
For NoMaD, $P_h$ is initialized from the original Dog-view
projector $P_d$, and the two projectors are trained independently.
For CityWalker, both projectors are identity mappings.

\noindent\textbf{Concat+linear fusion.}
We concatenate the two view features at each observation time
and project them to the original token dimension:
\begin{equation}
\mathbf f_t^{\mathrm{lin}}
=W_c
\begin{bmatrix}
\mathbf d_t\\
\mathbf h_t
\end{bmatrix}
+\mathbf b_c,
\qquad W_c\in\mathbb R^{D\times 2D}.
\label{eq:native_concat_linear}
\end{equation}
We initialize $W_c^{(0)}=\tfrac12[I_D\;I_D]$ and
$\mathbf b_c^{(0)}=\mathbf 0$, so the initial output
is the mean of the two visual tokens.

\noindent\textbf{Gated fusion.}
We learn an input-dependent weight for each feature channel:
\begin{equation}
\begin{aligned}
\mathbf w_t
&=\sigma\!\left(
W_g
\begin{bmatrix}
\mathbf d_t\\
\mathbf h_t
\end{bmatrix}
+\mathbf b_g
\right),\\
\mathbf f_t^{\mathrm{gate}}
&=(\mathbf 1-\mathbf w_t)\odot\mathbf d_t
+\mathbf w_t\odot\mathbf h_t.
\end{aligned}
\label{eq:native_gated_fusion}
\end{equation}
Here, $\sigma$ denotes the sigmoid function and $\odot$
denotes element-wise multiplication.
We initialize $W_g^{(0)}=\mathbf 0$ and
$\mathbf b_g^{(0)}=\mathbf 0$, giving
$\mathbf w_t^{(0)}=\tfrac12\mathbf 1$.

\noindent\textbf{Fused token sequence.}
For both methods, let $\mathbf f_t$ denote the fused token.
Let $\mathbf p_t$ be the original fixed sinusoidal
history-position embedding, and let $\mathbf g$ and
$\mathbf p_g$ denote the original goal token and its
position embedding. The Transformer receives
\begin{equation}
\begin{aligned}
X_{\mathrm{fused}}=\operatorname{Stack}\bigl(
&(\mathbf f_t+\mathbf p_t)_{t=1}^T,\\
&\mathbf g+\mathbf p_g\bigr),
\end{aligned}
\label{eq:native_fused_sequence}
\end{equation}
where $\operatorname{Stack}$ assembles tokens in the
specified order.
Both methods preserve the original sequence length,
giving $X_{\mathrm{fused}}\in\mathbb R^{(T+1)\times D}$.
Each method introduces $2D^2+D$ fusion parameters,
excluding the Human-view projector.
The original goal-encoding path, Transformer,
model-specific readout, and prediction heads are retained.

\subsection{Metrics}

Following CityWalker's evaluation protocol~\cite{liu2025citywalker},
we report mean maximum angular orientation error (MAOE),
angular orientation error at the fifth waypoint (AOE(5)),
average displacement error (ADE), final displacement error (FDE),
and offline arrival-classification accuracy.
Angular metrics use clips whose ground-truth fifth waypoint
is more than $1$\,m from the current origin.
CityWalker uses its original arrival head, while NoMaD
applies an $11$-step cutoff to its temporal-distance output.

Arrival labels are generated using CityWalker's released
temporal-goal sampler.
With probability $0.3$, an arrived-labelled goal is sampled uniformly from 6-11 steps ahead.
Otherwise, a non-arrived-labelled goal is sampled uniformly from 11-50 steps ahead, subject to available trajectory length. Both intervals include their endpoints.
At the shared $11$-step boundary, the label follows
the sampling branch.

Let $N$ denote the number of test clips, $K$ the number
of future waypoints, and $S$ the number of prediction samples
per clip. On CoEgoNav, $N=5{,}623$ and $K=5$.
We use $S=1$ for CityWalker and $S=8$ for NoMaD.
Let $\mathbf y_{ik}\in\mathbb R^2$ denote the ground-truth
waypoint at step $k$ of clip $i$, and let
$\hat{\mathbf y}_{isk}$ denote its prediction in sample $s$.

Let $\theta_{isk}$ denote the angular error in degrees,
computed using cosine similarity.
Cosine values are clipped to $[-1,1]$ before applying
$\arccos$ for numerical stability.

For the angular-eligible clip set
$\mathcal A=\{i:\|\mathbf y_{iK}\|_2>1\,\mathrm{m}\}$,
which contains $5{,}508$ clips, we compute
\begin{align}
\mathrm{MAOE}
&=\frac{1}{|\mathcal A|S}
\sum_{i\in\mathcal A}\sum_{s=1}^{S}
\max_{1\leq k\leq K}\theta_{isk},\\
\mathrm{AOE}(5)
&=\frac{1}{|\mathcal A|S}
\sum_{i\in\mathcal A}\sum_{s=1}^{S}\theta_{isK}.
\end{align}

Position errors are averaged over all $N$ test clips:
\begin{align}
\mathrm{ADE}
&=\frac{1}{NSK}
\sum_{i=1}^{N}\sum_{s=1}^{S}\sum_{k=1}^{K}
\|\hat{\mathbf y}_{isk}-\mathbf y_{ik}\|_2,\\
\mathrm{FDE}
&=\frac{1}{NS}
\sum_{i=1}^{N}\sum_{s=1}^{S}
\|\hat{\mathbf y}_{isK}-\mathbf y_{iK}\|_2.
\end{align}

For arrival labels $a_i$ and binary predictions $\hat a_i$,
\begin{equation}
\mathrm{Arrival}(\%)=
\frac{100}{N}\sum_{i=1}^{N}
\mathbf 1[\hat a_i=a_i].
\end{equation}

Each eligible clip receives equal weight.
For NoMaD, trajectory errors and maximum angular errors
are computed per diffusion sample before averaging across
samples and clips.

\subsection{Additional Quantitative Results}

Navigation results are averaged over five seeds.
The $\pm$ values denote sample standard deviations. All post-training runs use ten epochs. Bold marks the best unrounded mean within each model and column, separately for each test set.

\noindent\textbf{Scenario breakdown.}
Table~\ref{tab:multiseed_scenario_results} reports MAOE
across navigation scenarios.
Compared with single-view post-training, both fusion methods
reduce errors in Crossing, Crowd, and Other for both models,
while their effects on Turn vary.
For example, gated fusion reduces NoMaD's Crowd error
from $9.53^\circ$ to $8.07^\circ$, but its Turn error
increases from $35.52^\circ$ to $35.90^\circ$.
Turns remain the most challenging category for both models.

\noindent\textbf{Duplicated-view controls.}
Table~\ref{tab:multiseed_dogdog_results} evaluates the fusion
architectures with identical Dog-view histories in both input slots.
Using Human + Dog inputs instead reduces NoMaD's ADE
from $0.455$ to $0.384$\,m with gated fusion and
CityWalker's ADE from $0.209$ to $0.202$\,m with
concat+linear fusion.
These comparisons support the contribution of additional
visual evidence from the Human view beyond the fusion architecture.

\noindent\textbf{Cross-dataset transfer.}
Tables~\ref{tab:multiseed_transfer_citywalker}
and~\ref{tab:multiseed_transfer_nomad} show that transfer
effects depend on the model and evaluation domain.
With single-view inputs, post-training on CoEgoNav yields
a lower ADE on the CityWalker test set than post-training
on CityWalker for NoMaD ($0.765$ vs.\ $0.804$\,m),
but a higher ADE for CityWalker ($0.849$ vs.\ $0.661$\,m).
Joint post-training gives CityWalker its lowest external-test
MAOE of $11.55^\circ$, while NoMaD achieves its lowest
external-test ADE of $0.755$\,m with CoEgoNav-only
post-training and gated fusion.

\begin{table*}[t]
\centering
\small
\caption{\textbf{Scenario-wise MAOE ($^\circ$) on CoEgoNav.}
Mean averages the four displayed category scores within each seed.
All includes every eligible clip once.
Scenario labels may overlap.}
\label{tab:multiseed_scenario_results}
\resizebox{\textwidth}{!}{%
\begin{tabular}{lllcccccc}
\toprule
Model & View & Setting
& Turn ($4.98\%$) & Crossing ($6.35\%$)
& Crowd ($22.60\%$) & Other ($67.19\%$)
& Mean & All \\
\midrule
CityWalker & Dog only & Zero-shot
& $21.84 \pm 0.00$ & $8.30 \pm 0.00$ & $6.42 \pm 0.00$
& $5.89 \pm 0.00$ & $10.61 \pm 0.00$ & $6.81 \pm 0.00$ \\

CityWalker & Dog only & Post-training
& $20.61 \pm 0.13$ & $7.90 \pm 0.04$ & $6.19 \pm 0.07$
& $5.51 \pm 0.04$ & $10.05 \pm 0.04$ & $6.45 \pm 0.05$ \\

\rowcolor{gray!15}
CityWalker & Human + Dog & Post-training (concat + linear)
& $\mathbf{20.49} \pm 0.31$ & $7.86 \pm 0.05$
& $6.02 \pm 0.13$ & $\mathbf{5.40} \pm 0.05$
& $\mathbf{9.94} \pm 0.10$ & $\mathbf{6.31} \pm 0.03$ \\

\rowcolor{gray!15}
CityWalker & Human + Dog & Post-training (gated fusion)
& $21.17 \pm 0.34$ & $\mathbf{7.75} \pm 0.17$
& $\mathbf{5.94} \pm 0.08$ & $5.41 \pm 0.05$
& $10.07 \pm 0.08$ & $6.31 \pm 0.03$ \\

\midrule
NoMaD & Dog only & Zero-shot
& $42.54 \pm 0.57$ & $29.65 \pm 0.09$ & $29.13 \pm 0.19$
& $19.08 \pm 0.05$ & $30.10 \pm 0.13$ & $22.83 \pm 0.05$ \\

NoMaD & Dog only & Post-training
& $\mathbf{35.52} \pm 0.99$ & $12.00 \pm 0.80$
& $9.53 \pm 1.08$ & $7.54 \pm 0.61$
& $16.15 \pm 0.76$ & $9.32 \pm 0.69$ \\

\rowcolor{gray!15}
NoMaD & Human + Dog & Post-training (concat + linear)
& $35.69 \pm 0.72$ & $\mathbf{11.08} \pm 0.21$
& $8.09 \pm 0.27$ & $6.97 \pm 0.09$
& $\mathbf{15.46} \pm 0.18$ & $8.57 \pm 0.12$ \\

\rowcolor{gray!15}
NoMaD & Human + Dog & Post-training (gated fusion)
& $35.90 \pm 1.16$ & $11.15 \pm 0.62$
& $\mathbf{8.07} \pm 0.40$ & $\mathbf{6.93} \pm 0.42$
& $15.51 \pm 0.63$ & $\mathbf{8.55} \pm 0.44$ \\
\bottomrule
\end{tabular}%
}
\end{table*}

\begin{table*}[t]
\centering
\small
\caption{\textbf{Dog-only fusion controls on CoEgoNav.}
Both input slots receive the same Dog-view history.
Each fusion control matches the architecture and parameter count of its Human + Dog counterpart.}
\label{tab:multiseed_dogdog_results}
\resizebox{\textwidth}{!}{%
\begin{tabular}{lllrrrrr}
\toprule
Model & View & Setting
& MAOE ($^\circ$)$\downarrow$
& AOE(5) ($^\circ$)$\downarrow$
& ADE (m)$\downarrow$
& FDE (m)$\downarrow$
& Arrival (\%)$\uparrow$ \\
\midrule
CityWalker & Dog only & Post-training
& $6.45 \pm 0.05$ & $3.81 \pm 0.04$
& $0.215 \pm 0.008$ & $0.345 \pm 0.012$
& $\mathbf{93.3} \pm 0.1$ \\

\rowcolor{gray!15}
CityWalker & Dog + Dog & Post-training (concat + linear)
& $\mathbf{6.38} \pm 0.10$ & $\mathbf{3.80} \pm 0.11$
& $\mathbf{0.209} \pm 0.006$ & $\mathbf{0.338} \pm 0.011$
& $93.2 \pm 0.1$ \\

\rowcolor{gray!15}
CityWalker & Dog + Dog & Post-training (gated fusion)
& $6.45 \pm 0.05$ & $3.81 \pm 0.04$
& $0.215 \pm 0.008$ & $0.345 \pm 0.012$
& $\mathbf{93.3} \pm 0.1$ \\

\midrule
NoMaD & Dog only & Post-training
& $\mathbf{9.32} \pm 0.69$ & $\mathbf{7.15} \pm 0.69$
& $\mathbf{0.441} \pm 0.058$ & $\mathbf{0.764} \pm 0.096$
& $\mathbf{71.0} \pm 0.9$ \\

\rowcolor{gray!15}
NoMaD & Dog + Dog & Post-training (concat + linear)
& $9.91 \pm 0.59$ & $8.01 \pm 0.62$
& $0.460 \pm 0.032$ & $0.811 \pm 0.058$
& $70.8 \pm 0.7$ \\

\rowcolor{gray!15}
NoMaD & Dog + Dog & Post-training (gated fusion)
& $9.73 \pm 0.74$ & $7.73 \pm 0.80$
& $0.455 \pm 0.036$ & $0.795 \pm 0.065$
& $70.7 \pm 0.3$ \\
\bottomrule
\end{tabular}%
}
\end{table*}
\begin{table*}[t]
\centering
\small
\caption{\textbf{Cross-dataset transfer of CityWalker.}
Each entry reports CoEgoNav / CityWalker test results.
Dual-view inputs use paired Human and Dog images for CoEgoNav and duplicated single-camera images for CityWalker.}
\label{tab:multiseed_transfer_citywalker}
\resizebox{\textwidth}{!}{%
\begin{tabular}{lllrrrrr}
\toprule
Post-training data & View & Setting
& MAOE ($^\circ$)$\downarrow$
& AOE(5) ($^\circ$)$\downarrow$
& ADE (m)$\downarrow$
& FDE (m)$\downarrow$
& Arrival (\%)$\uparrow$ \\
\midrule
None & Dog only & Zero-shot
& $6.81$ / $12.59$ & $4.09$ / $5.05$
& $0.246$ / $0.870$ & $0.406$ / $1.343$
& $92.7$ / $84.3$ \\

\midrule
CityWalker & Dog only & Post-training
& $6.76$ / $11.69$ & $4.26$ / $4.73$
& $0.333$ / $0.661$ & $0.570$ / $0.996$
& $91.3$ / $87.0$ \\

\rowcolor{gray!15}
CityWalker & Human + Dog & Post-training (concat + linear)
& $6.72$ / $11.56$ & $4.23$ / $4.62$
& $0.276$ / $0.661$ & $0.465$ / $0.995$
& $91.8$ / $87.2$ \\

\rowcolor{gray!15}
CityWalker & Human + Dog & Post-training (gated fusion)
& $6.78$ / $11.69$ & $4.26$ / $4.73$
& $0.347$ / $0.661$ & $0.599$ / $0.996$
& $90.7$ / $87.0$ \\

\midrule
Ours & Dog only & Post-training
& $6.45$ / $12.03$ & $3.81$ / $4.75$
& $0.215$ / $0.849$ & $0.345$ / $1.312$
& $\mathbf{93.3}$ / $83.8$ \\

\rowcolor{gray!15}
Ours & Human + Dog & Post-training (concat + linear)
& $\mathbf{6.31}$ / $12.96$ & $\mathbf{3.65}$ / $5.37$
& $\mathbf{0.202}$ / $0.854$ & $\mathbf{0.325}$ / $1.320$
& $93.2$ / $84.1$ \\

\rowcolor{gray!15}
Ours & Human + Dog & Post-training (gated fusion)
& $6.31$ / $12.17$ & $3.68$ / $4.81$
& $0.203$ / $0.847$ & $0.329$ / $1.309$
& $93.2$ / $84.5$ \\

\midrule
Ours + CityWalker & Dog only & Post-training
& $6.37$ / $\mathbf{11.55}$
& $3.74$ / $\mathbf{4.47}$
& $0.223$ / $0.661$
& $0.360$ / $\mathbf{0.994}$
& $93.2$ / $\mathbf{87.7}$ \\

\rowcolor{gray!15}
Ours + CityWalker & Human + Dog
& Post-training (concat + linear)
& $6.34$ / $11.63$ & $3.76$ / $4.61$
& $0.210$ / $\mathbf{0.660}$
& $0.342$ / $0.995$
& $93.1$ / $87.7$ \\

\rowcolor{gray!15}
Ours + CityWalker & Human + Dog
& Post-training (gated fusion)
& $6.35$ / $11.66$ & $3.69$ / $4.58$
& $0.222$ / $0.670$ & $0.362$ / $1.012$
& $93.2$ / $87.4$ \\
\bottomrule
\end{tabular}%
}
\end{table*}


\begin{table*}[t]
\centering
\small
\caption{\textbf{Cross-dataset transfer of NoMaD.}
Each entry reports CoEgoNav / CityWalker test results.
Dual-view inputs use paired Human and Dog images for CoEgoNav and duplicated single-camera images for CityWalker.}
\label{tab:multiseed_transfer_nomad}
\resizebox{\textwidth}{!}{%
\begin{tabular}{lllrrrrr}
\toprule
Post-training data & View & Setting
& MAOE ($^\circ$)$\downarrow$
& AOE(5) ($^\circ$)$\downarrow$
& ADE (m)$\downarrow$
& FDE (m)$\downarrow$
& Arrival (\%)$\uparrow$ \\
\midrule
None & Dog only & Zero-shot
& $22.83$ / $13.04$ & $21.65$ / $6.75$
& $1.039$ / $0.803$ & $1.886$ / $1.271$
& $67.1$ / $\mathbf{73.8}$ \\
\midrule
CityWalker & Dog only & Post-training
& $12.50$ / $12.74$ & $10.46$ / $6.18$
& $0.720$ / $0.804$ & $1.251$ / $1.258$
& $71.1$ / $73.5$ \\

\rowcolor{gray!15}
CityWalker & Human + Dog & Post-training (concat + linear)
& $10.06$ / $12.69$ & $8.34$ / $6.30$
& $0.629$ / $0.818$ & $1.102$ / $1.289$
& $70.5$ / $73.0$ \\

\rowcolor{gray!15}
CityWalker & Human + Dog & Post-training (gated fusion)
& $10.35$ / $12.86$ & $8.57$ / $6.33$
& $0.644$ / $0.816$ & $1.125$ / $1.282$
& $70.5$ / $73.1$ \\
\midrule
Ours & Dog only & Post-training
& $9.32$ / $12.43$ & $7.15$ / $\mathbf{5.85}$
& $0.441$ / $0.765$ & $0.764$ / $1.188$
& $71.0$ / $72.5$ \\

\rowcolor{gray!15}
Ours & Human + Dog & Post-training (concat + linear)
& $8.57$ / $12.44$ & $\mathbf{6.57}$ / $5.97$
& $0.389$ / $0.760$ & $0.676$ / $1.184$
& $70.6$ / $71.7$ \\

\rowcolor{gray!15}
Ours & Human + Dog & Post-training (gated fusion)
& $\mathbf{8.55}$ / $\mathbf{12.35}$
& $6.58$ / $5.91$
& $\mathbf{0.384}$ / $\mathbf{0.755}$
& $\mathbf{0.667}$ / $\mathbf{1.175}$
& $\mathbf{71.2}$ / $72.5$ \\
\midrule
Ours + CityWalker & Dog only & Post-training
& $9.44$ / $12.69$ & $7.48$ / $6.22$
& $0.472$ / $0.785$ & $0.818$ / $1.224$
& $70.4$ / $72.4$ \\

\rowcolor{gray!15}
Ours + CityWalker & Human + Dog
& Post-training (concat + linear)
& $8.74$ / $12.61$ & $6.83$ / $6.25$
& $0.428$ / $0.781$ & $0.747$ / $1.224$
& $71.0$ / $72.3$ \\

\rowcolor{gray!15}
Ours + CityWalker & Human + Dog
& Post-training (gated fusion)
& $8.56$ / $12.58$ & $6.57$ / $6.11$
& $0.420$ / $0.773$ & $0.726$ / $1.205$
& $71.1$ / $73.5$ \\
\bottomrule
\end{tabular}%
}
\end{table*}

\subsection{Qualitative Results}
\label{sec:supp_nav_examples}

\begin{figure*}
    \centering
    \includegraphics[width=\linewidth]{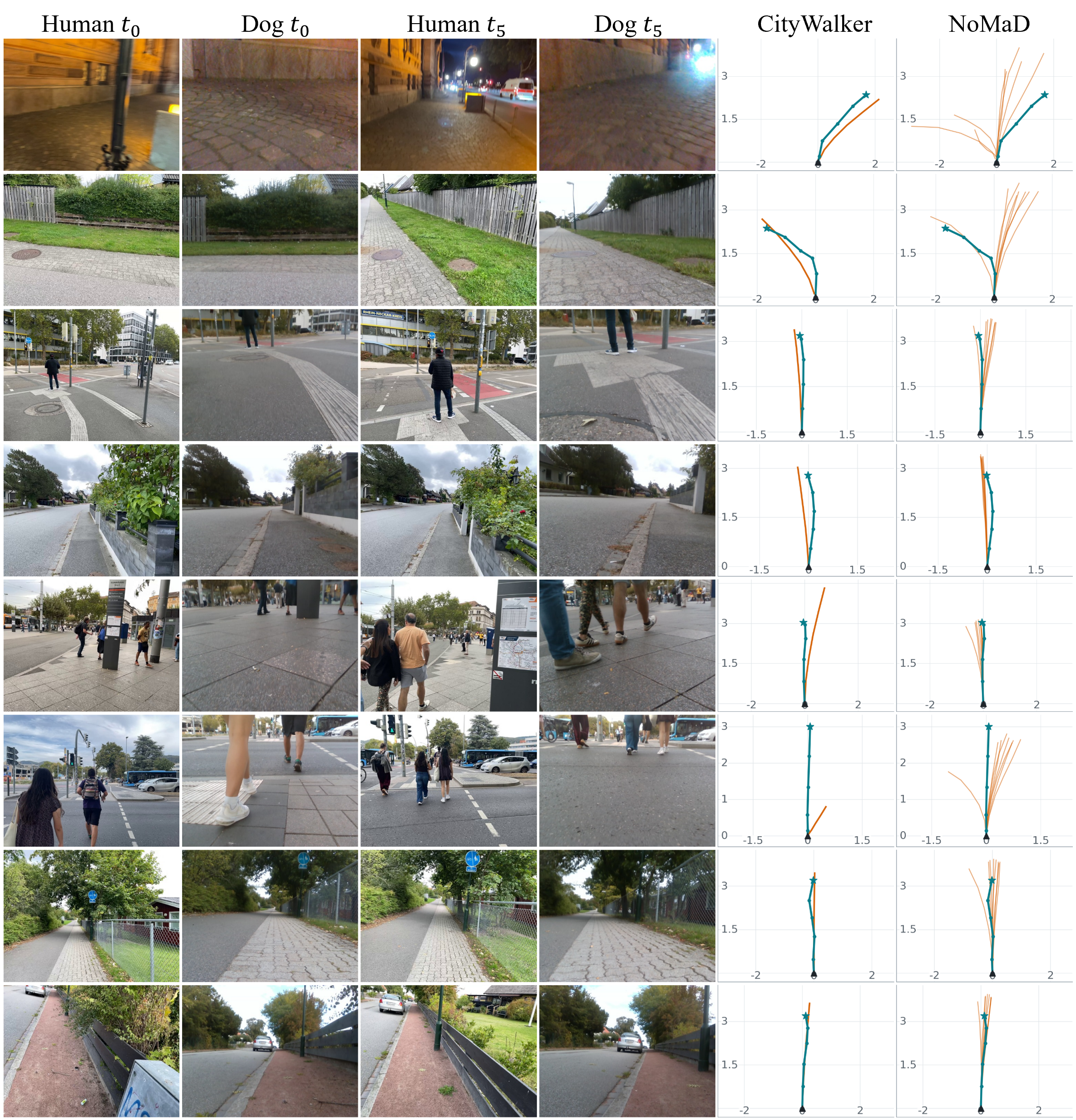}
    \caption{\textbf{Trajectory predictions from CityWalker and NoMaD.}
    Each row shows paired Human and Dog views at $t_0$ and $t_5$, followed by the model predictions. The $t_5$ frames are shown for reference and are not model inputs. \textcolor{teal}{Teal} denotes the reference trajectory and \textcolor{orange}{orange} denotes predictions. Coordinates are in metres relative to the current robot pose.}
    \label{fig:supp_pointnav_case_study}
\end{figure*}

\begin{figure*}
    \centering
    \includegraphics[width=\linewidth]{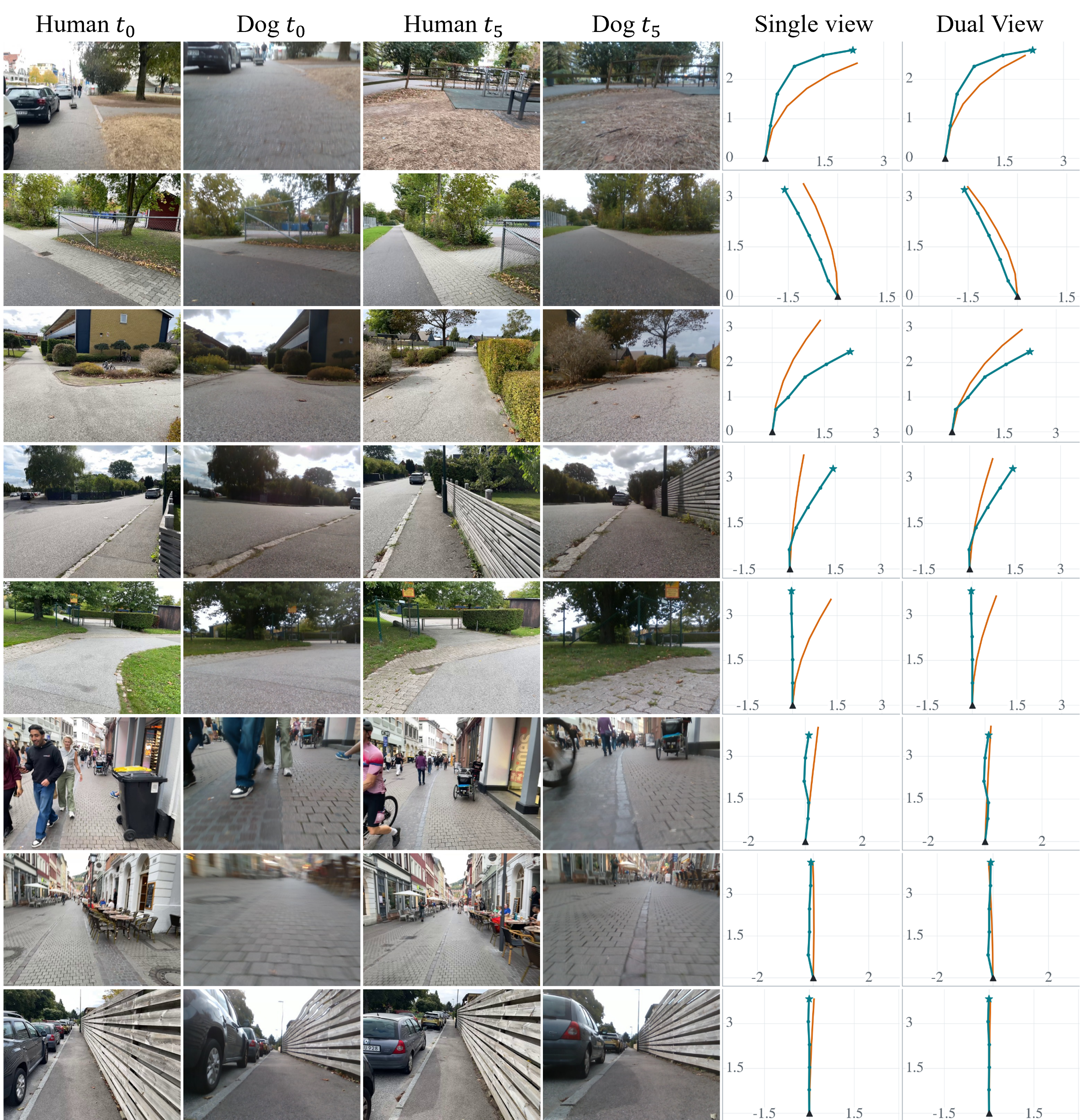}
    \caption{\textbf{Single-view and dual-view trajectory predictions with CityWalker.}
    Each row compares Dog-only and Human + Dog inputs for the same scene. The $t_5$ frames are shown for reference and are not model inputs. \textcolor{teal}{Teal} denotes the reference trajectory and \textcolor{orange}{orange} denotes predictions. Coordinates are in metres relative to the current robot pose.}
    \label{fig:supp_citywalker_trajectories}
\end{figure*}

\begin{figure*}
    \centering
    \includegraphics[width=\linewidth]{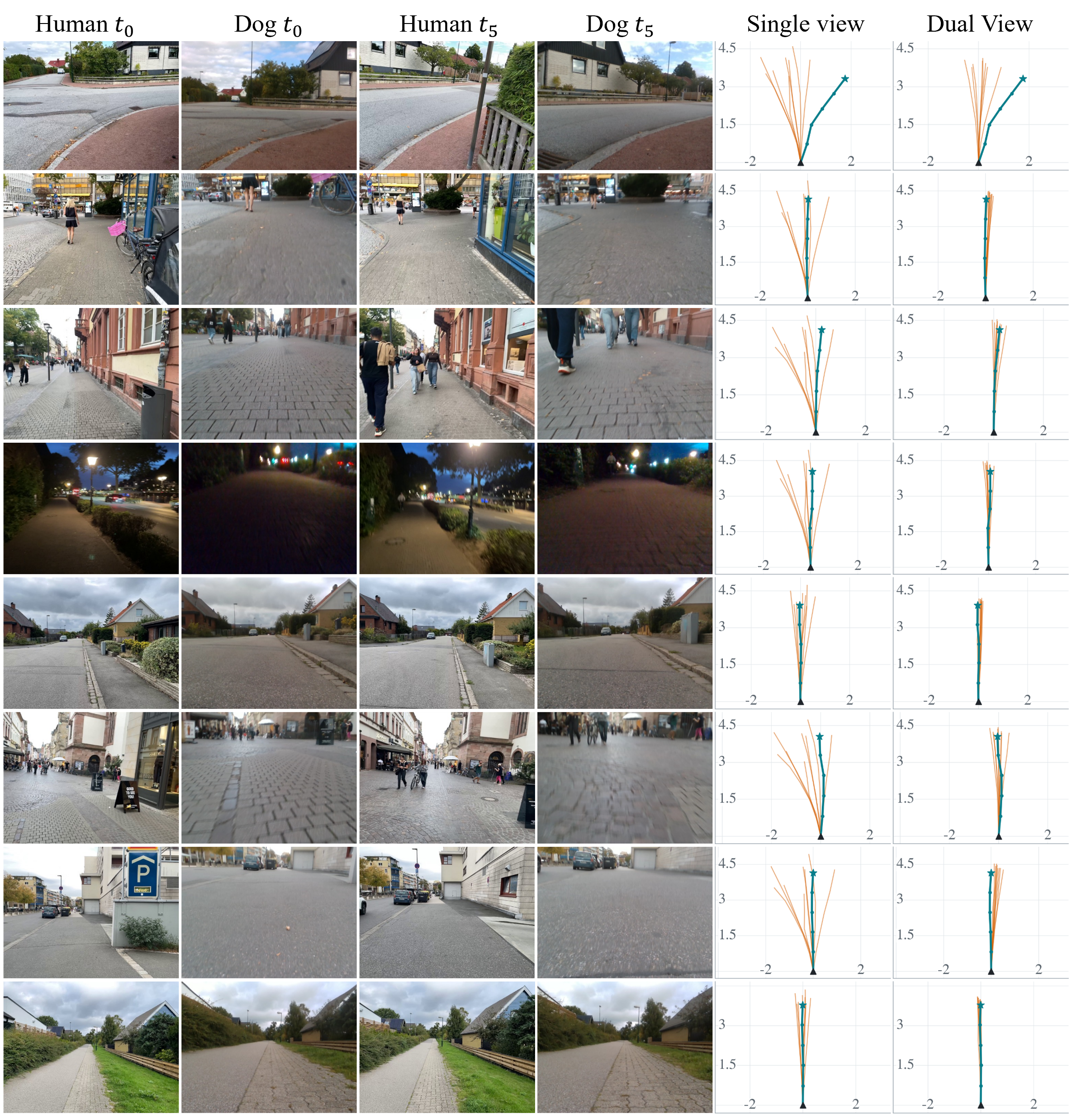}
    \caption{\textbf{Single-view and dual-view trajectory predictions with NoMaD.}
    Each row compares trajectory samples generated from Dog-only and Human + Dog inputs. The $t_5$ frames are shown for reference and are not model inputs. \textcolor{teal}{Teal} denotes the reference trajectory and \textcolor{orange}{orange} denotes predictions. Coordinates are in metres relative to the current robot pose.}
    \label{fig:supp_nomad_trajectories}
\end{figure*}

Fig.~\ref{fig:supp_pointnav_case_study}-
\ref{fig:supp_nomad_trajectories} show additional trajectory
predictions across turns, crossings, crowded scenes, and narrow paths.
The paired images illustrate differences in scene coverage
between the Human and Dog views.
The examples show both closer agreement with the recorded
trajectory when the Human view is included and remaining
prediction errors.

\clearpage

\section{CoEgoQA Benchmark}
\label{sec:qa_benchmark_supp}
\lstdefinestyle{qabox}{
  basicstyle=\fontsize{9}{10.5}\selectfont\rmfamily,
  columns=fullflexible,
  keepspaces=true,
  breaklines=true,
  breakautoindent=false,
  breakindent=0pt,
  xleftmargin=0.8em,
  aboveskip=2pt,
  belowskip=4pt
}
\tcbset{qabox/.style={left=1.5mm,right=1.5mm,top=1mm,bottom=1mm,
  fontupper=\fontsize{9}{10.5}\selectfont\rmfamily}}

\begin{figure*}[t]
\centering
\includegraphics[width=\textwidth,page=1]{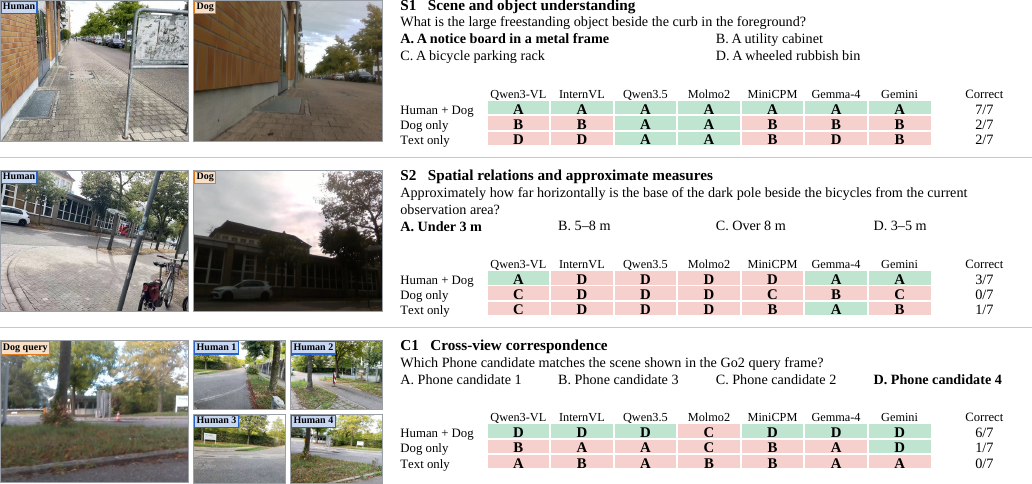}
\caption{\textbf{Present-task examples.} Each row shows the released views, question, key, and predictions under the
three input conditions. Green and red indicate correct and incorrect predictions, respectively.}
\label{fig:supp_qa_examples}
\end{figure*}

Figures~\ref{fig:supp_qa_examples}-\ref{fig:supp_qa_examples_c} illustrate questions from ten CoEgoQA tasks,
along with model predictions under three input conditions.
The \textit{Present} tasks include Scene and Object Understanding (S1),
Spatial Relations and Approximate Measures (S2), and
Cross-view Correspondence (C1).
The \textit{Past} tasks include Scene Memory (M1),
Route and Action Memory (M2), Landmark Memory (M3),
and Action-anchored Scene Memory (M4).
The \textit{Future} tasks include Landmark Order along a Given Route (F1),
Goal-directed Local Route Planning (F2), and
Next Action and Its Cause (F3).

\subsection{Metadata Extraction}
\label{sec:supp_metadata}

\begin{figure*}[t]
\centering
\includegraphics[width=\textwidth]{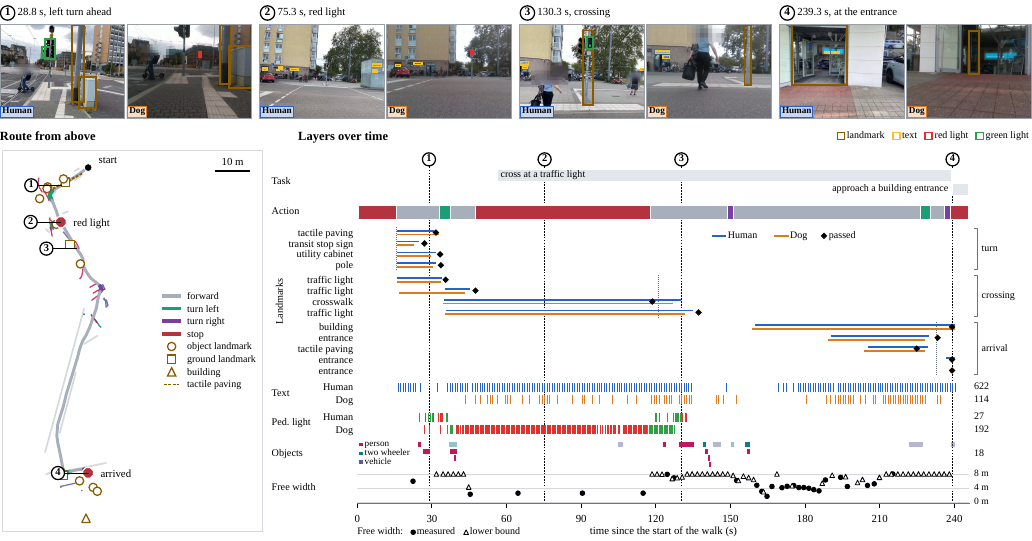}
\caption{\textbf{Extracted metadata for an example session.}
Top: four anonymized frame pairs with landmark, scene-text, and pedestrian-signal annotations. Bottom left: the LIO route, robot actions, stops, and mapped landmarks. Bottom right: temporal annotations of tasks, actions, landmarks, scene text, pedestrian signals, tracked objects, and free width along the route.}
\label{fig:supp_metadata_session}
\end{figure*}

Across 178 recordings, we derive session-level metadata, 2\,Hz frame-pair annotations, and event- and object-level annotations. Metric positions are in session-local LIO frames. Annotations support question construction but are not provided to evaluated models, which receive only questions and privacy-filtered frames. Table~\ref{tab:supp_metadata_layers} and Fig.~\ref{fig:supp_metadata_session} summarize the metadata layers and an example session.

For landmark annotations, we estimate view-specific visibility by projecting mapped landmarks into each camera, subject to field-of-view, map-based occlusion, and distance constraints (30\,m for objects, 15\,m for ground features, and 50\,m for buildings). Passing events are identified as local minima of the robot-landmark distance within $\pm10$\,s, retaining candidates within 40\,m and no more than 10\,m above the session minimum. Candidates are merged unless separated by at least 10\,s and an intervening distance increase of at least 5\,m above the larger candidate distance.

\subsection{Question Construction}
\label{sec:supp_generation}

For each task, query timestamps and input frames are sampled from the recordings. Task-specific rules determine the reference facts and constraints used to construct the questions, as described below.

\noindent\textbf{Present tasks.}
Present tasks are anchored at synchronized Human-Dog observations at query time $t_0$. For S2, object-object distances are computed between mapped ground-contact points and quantized into $[0,2.5)$, $[2.5,5)$, $[5,8)$, and $[8,\infty)$ metres. We apply a heuristic filtering margin of $0.71$\,m, derived from a nominal $0.5$\,m margin per object. Observation distances are measured horizontally from each camera to the target object, using bins $[0,3)$, $[3,5)$, $[5,8)$, and $[8,\infty)$ metres. Their filtering margins are $\epsilon_i=0.5\,\mathrm{m}+e_i^{\mathrm{pose}}$, where $e_i^{\mathrm{pose}}$ is the pose-alignment RMSE. These margins are heuristic rather than calibrated error bounds. Distance questions are retained only when the corresponding intervals lie entirely within a single answer bin, and both camera-specific intervals must agree on the same bin.

For C1, frame matching identifies the synchronized Human frame corresponding to a Dog-view query, with distractors separated by at least 5\,s and 3\,m in horizontal position. For object correspondence, models identify which of four candidate regions in the Human view corresponds to a highlighted object in the Dog view.

\noindent\textbf{Past tasks.}
Past tasks use histories of up to 60\,s ending at $t_0$. M1 evaluates scene content at specified history times. M2 derives reference actions from robot motion, with straight segments limited to $10^\circ$ of heading change over 6\,s, stops lasting at least 2\,s, and a $45^\circ$ threshold for turn-order questions. For action-at-place questions, actions are associated with landmarks, preferably within 12\,m and visible during the preceding 6\,s. M3 uses annotated landmark visibility and passing order. M4 targets fixed objects visible within 5\,s after a turn or start, or before a stop, but no longer visible at $t_0$. Distractors are excluded from the target window.

\noindent\textbf{Future tasks.}
Future-task labels are derived from the recorded continuation after $t_0$, which is withheld from evaluated models. F1 determines the passing order of three landmarks visible at $t_0$. The landmarks must be passed within 30\,m along the route, in distinct frames, and separated by at least 3.5\,m. For F2, a target is selected to match the stated intention. Its reference route distance is $d=s(t_g)-s(t_0)$. The distance $N$ stated in the correct option must satisfy $N\in[d-3,d+\max(5,0.4d)]$. Distance answers are rounded to 1\,m below 10\,m and to 5\,m otherwise. F3 labels the next action and its annotated cause. The labels distinguish stops beginning 1.5-5\,s after $t_0$ due to red lights, traffic, or arrival, continued walking without stopping within 8\,s, and, when the robot is initially stationary, resuming movement or continuing to wait.

\noindent\textbf{Question generation and verification.}
The selected frames and annotation-derived facts are provided to GPT-6.1 Sol to generate four-option multiple-choice questions. Model-generated annotations are treated as candidate facts rather than verified ground truth. Automated checks verify the number of options, a single marked answer, and references to the supplied facts. All $2{,}041$ released questions across ten tasks were manually reviewed. Figures~\ref{fig:supp_generation_system}-\ref{fig:supp_generation_template} show abridged prompts and request formats. The complete prompts are archived.

\subsection{Evaluation}
\label{sec:supp_evaluation}

All questions follow the single-choice format in Fig.~\ref{fig:supp_evaluation_template}. We evaluate three input conditions: Human + Dog uses both views, Dog only excludes Human frames, and Text only replaces all images with black frames while preserving their labels. Questions and options remain identical across conditions. Responses are scored by exact match to the reference answer without an LLM judge. Mean accuracy is the unweighted average across ten tasks. The Human-view gain is the difference between Human + Dog and Dog-only mean accuracy in percentage points.

\clearpage

\begin{figure*}[p]
\centering
\includegraphics[width=\textwidth,page=2]{figure/qa_examples_noreason.pdf}
\caption{\textbf{Past-task examples. Green and red indicate correct and incorrect predictions,
respectively.}}
\label{fig:supp_qa_examples_b}
\end{figure*}

\begin{figure*}[p]
\centering
\includegraphics[width=\textwidth,page=3]{figure/qa_examples_noreason.pdf}
\caption{\textbf{Future-task examples.}
Models receive only the current frames at $t_0$.
Later frames are shown to verify the reference answers and are withheld from the models. Green and red indicate correct and incorrect predictions,
respectively.
}
\label{fig:supp_qa_examples_c}
\end{figure*}
\clearpage

\begin{table*}[t]
\centering
\caption{\textbf{Metadata layers used for CoEgoQA construction.}
Extraction methods, dependencies, verification, and associated QA tasks.}
\label{tab:supp_metadata_layers}
\footnotesize
\setlength{\tabcolsep}{4pt}
\renewcommand{\arraystretch}{1.12}
\begin{tabular}{@{}p{2.8cm}p{7.7cm}p{3.9cm}p{1.75cm}@{}}
\toprule
Layer & Extraction and dependencies & Verification & Tasks \\
\midrule

Actions &
LIO speed and yaw rate are segmented into forward, backward, turn, rotate, and stop events (stable segments $\geq1$\,s).
&
Recorded commands retained for consistency checks.
& M2, M4, F3 \\

Stop reasons &
Detected stop events are assigned reasons, including traffic lights, pedestrians, obstacles, and arrival.
&
All 298 stop reasons manually annotated.
& F3 \\

Landmarks &
Grounding DINO detection, SAM~2.1 segmentation, and SegFormer filtering around action changes. Mapped landmarks and camera poses provide visibility, appearance order, and passing events.
&
1{,}530 human-reviewed records; 86 reviewed landmark labels propagated across sessions.
& S1, S2, M1--M4, C1, F1, F2 \\

Scene text &
CRAFT detection and Qwen2-VL-2B recognition in both views at 1\,Hz. Readings are merged into instances and localized in 3D using depth.
&
Qualitatively inspected in 10 sessions.
& M1, M4 \\

Tracked objects &
COCO Faster R-CNN detects people, two-wheelers, and vehicles in frame pairs, followed by 3D tracking within 10\,m. Closest approach is derived from LiDAR.
&
Motion labels manually spot-checked; retained moving-vehicle cases additionally inspected.
& S1, M1, M4, F3 \\

Pedestrian signals &
HSV-based classification of detected traffic-light regions into red, green, and off/unclear states.
&
Automatic states spot-checked; selected green-start states reviewed separately.
& S1, F3 \\

Passability &
Free width along the LIO route is estimated from
the odometry map (10\,cm grid) after removing moving
objects, at 0.5\,m intervals.
&
Measured, lower-bound, and unknown cases distinguished.
& S2 \\

Cross-view evidence &
Synchronized frame pairs and aligned camera poses
from FAST-LIVO2 and VGGT-$\Omega$, combined with
view-specific landmark, text, and object evidence.
&
Frame correspondences from synchronization.
& C1 \\

\bottomrule
\end{tabular}
\end{table*}

\begin{figure*}[t]
\centering
\begin{tcolorbox}[qabox]
\textcolor{blue}{system\_prompt} (abridged) =
\begin{lstlisting}[style=qabox]
ROLE AND INPUT
Author one four-option single-choice visual question for the requested task; return no_valid_question when evidence is insufficient. Phone is the Human chest-mounted view and Go2 is the Dog view. S uses CURRENT, M uses HISTORY and CURRENT, C1 uses cross-view candidates, and F uses CURRENT plus a private continuation. Hidden frames and private annotations must not appear in public wording.

CORE RULES
1. Ground visual distinctions in released pixels; a missing detection does not establish absence.
2. Give one correct option and three plausible, mutually exclusive distractors; skip if four valid options cannot be formed.
3. Keep options comparable in meaning, specificity and length, and make every distractor false.
4. Identify targets using stable visible anchors that do not reveal the answer; keep left/right relations consistent across views.
5. Use only supported private facts, and do not expose locations, identities, file names or private IDs.
6. Except for C1, the fixed question and options must remain semantically complete when either view is removed; one-view answerability is allowed.

TASK SUMMARY
S1: current scene, objects, surfaces, facilities, attributes and bounded counts.
S2: spatial relations and coarse annotation-supported distances.
M1: general scene content in specified history frames, including objects, counts and local relations.
M2: actions at visible places along the past route.
M3: annotated fixed landmarks along the route and their passing order.
M4: fixed objects seen before or after a past action event.
C1: same-moment frame matching or highlighted-object correspondence across views.
F1: future passing order of three CURRENT-visible fixed targets.
F2: route guidance to a CURRENT-visible goal, using future frames only to verify the route.
F3: the next action and reason, with the cause visible in CURRENT and the action verified privately.

EVIDENCE AND OUTPUT
Distinguish visible, not visible and unclear evidence; unlisted evidence is unknown. Return schema-valid JSON and cite only supplied fact IDs and frame keys.
\end{lstlisting}
\end{tcolorbox}
\caption{\textbf{Abridged reference prompt.} Focus-specific rules are omitted; exact run prompts are archived.}
\label{fig:supp_generation_system}
\end{figure*}

\begin{figure*}[t]
\centering
\begin{tcolorbox}[qabox]
\textcolor{blue}{user\_prompt} (abridged) =
\begin{lstlisting}[style=qabox]
F1: Phone view (current frame)  <image>
F2: Go2 view (current frame)    <image>
{
 "requested_task": "S1",
 "question_focus": "anchored_facility",
 "private_facts": {"facts": [
   {"fact_id": "f01", "statement": "A bench is visible in F1",
    "status": "VERIFIED_GT", "evidence_images": ["F1"]},
   {"fact_id": "f02", "statement": "A pole is visible in F1",
    "status": "VERIFIED_GT", "evidence_images": ["F1"]}
 ]}
}
\end{lstlisting}
\textcolor{blue}{response\_structure} (selected fields) =
\begin{lstlisting}[style=qabox]
status: ok | no_valid_question
question: string
options[4]: {text, is_correct, fact_ids, basis}
content_evidence_source: phone_only | go2_only | either_view | joint_required
evidence_units: [{statement, frame_keys, views}]
privacy_issue: boolean
\end{lstlisting}
\end{tcolorbox}
\caption{\textbf{Abridged request and response structure.} F1 and F2 denote frame identifiers rather than Future-task categories.}
\label{fig:supp_generation_template}
\end{figure*}

\begin{figure*}[t]
\centering
\begin{tcolorbox}[qabox]
\textcolor{blue}{system\_prompt} =
\begin{lstlisting}[style=qabox]
You answer test questions for a walking-assistance system. Images, when given, come from two synchronised cameras: Phone, on a chest mount worn by a walking person, and Go2, the front camera of a quadruped robot close to the ground. The person walks about one step behind the robot and to its right; both cameras face roughly the walking direction. Each image is introduced by its label. Reply with one option letter only.
\end{lstlisting}
\textcolor{blue}{user\_prompt} (S1 item, Human + Dog) =
\begin{lstlisting}[style=qabox]
2 image(s) provided.
[Image 1] Phone view (current frame)
<image>
[Image 2] Go2 view (current frame)
<image>
Traveller-assistance QA: four options A-D, exactly one of which is correct; scored by exact match. Answer only from the supplied images.

Question: What is the large freestanding object beside the curb in the foreground? Select one answer.
A. A notice board in a metal frame
B. A utility cabinet
C. A bicycle parking rack
D. A wheeled rubbish bin

Answer with a single letter: A, B, C or D. Always choose one option, even if the input seems insufficient.
\end{lstlisting}
\textcolor{blue}{reference\_answer} = A
\end{tcolorbox}
\caption{\textbf{Evaluation prompt for an S1 item.}
The example uses Human + Dog inputs.
The reference answer is shown for illustration and is withheld from the model.}
\label{fig:supp_evaluation_template}
\end{figure*}

\end{document}